%% file: main.tex
\RequirePackage{fix-cm}
\documentclass{article}
\usepackage{iclr2027_conference,times}
\usepackage{amsmath,amssymb,amsthm}
\usepackage{pifont}
\newcommand{\blackheartsuit}{\mathord{\text{\ding{170}}}}
\usepackage{booktabs,tabularx,array}
\usepackage{graphicx}
\usepackage[table]{xcolor}
\usepackage{xurl}
\usepackage{url}
\usepackage{placeins}
\usepackage{afterpage}
\usepackage{wrapfig}
\usepackage{ragged2e}
\usepackage{algorithm}
\usepackage{algpseudocode}
\usepackage{hyperref}
\iclrfinalcopy

\newcolumntype{Y}{>{\centering\arraybackslash}X}
\definecolor{oursrow}{HTML}{DFEAFB}
\definecolor{greedyrow}{HTML}{EEEEEE}
\definecolor{ablationrow}{HTML}{ECE3F1}
\definecolor{resultgain}{HTML}{20714B}
\definecolor{resultloss}{HTML}{9B5870}
\makeatletter
\AtBeginDocument{\def\hyper@natlinkstart#1{}\let\hyper@natlinkend\@empty\def\hyper@natlinkbreak#1#2{#1}}
\makeatother
\title{Attending Yet Hallucinating: Inhibitory\\
Evidence Deficits in Vision-language Models}
\author{\makebox[\dimexpr\textwidth-2\tabcolsep\relax][c]{\begin{tabular}{c}\small Xian Li$^{\blacklozenge\blackheartsuit}$\quad Hongwei Zhu$^{\blacklozenge\blackheartsuit}$\quad Yuanhe Tian$^{\blackheartsuit\heartsuit}$\thanks{Corresponding authors: Yuanhe Tian (tianyuanhe@zgci.ac.cn) and Yan Song (clksong@gmail.com)}\quad Tianyu Li$^{\blacklozenge}$\quad Guoqing Wang$^{\blacklozenge\lozenge}$\quad Yan Song$^{\spadesuit}$\textsuperscript{*}\\[0.5em]\normalfont\small $\blacklozenge$ University of Electronic Science and Technology of China \quad $\blackheartsuit$ Zhongguancun Academy\\ \normalfont\small $\heartsuit$ Zhongguancun Institute of Artificial Intelligence \quad $\lozenge$ Novaxis AI Research Institute\\ \normalfont\small $\spadesuit$ University of Science and Technology of China\end{tabular}}}

\begin{document}
\maketitle
\input{sections/abstract}
\afterpage{%
\begin{figure}[!t]
 \setlength{\abovecaptionskip}{7pt}
 \centering
 \includegraphics[width=\linewidth]{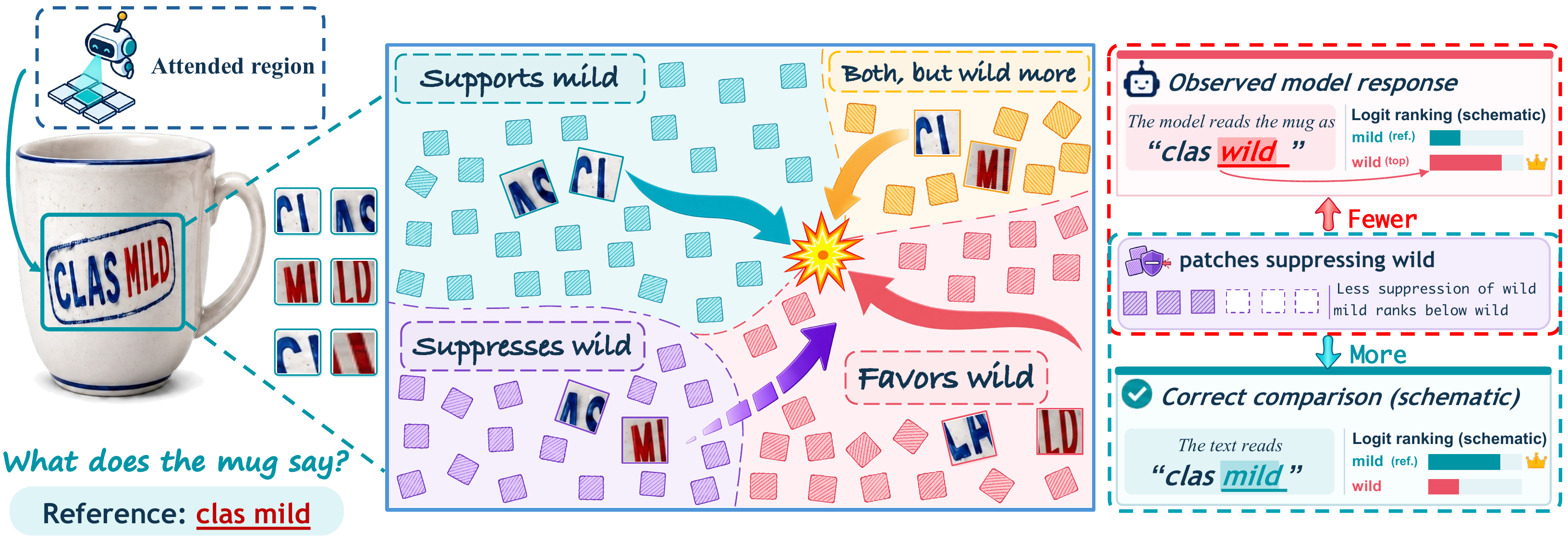}
 \caption{\textbf{Attending to the relevant region does not ensure a correct answer.}
 The model reads \textit{``clas mild''} as \textit{``clas wild''}. In the schematic,
 direct support persists, and weaker suppression leaves the competing token ranked first.}
 \label{fig:teaser}
\end{figure}
}
\input{sections/introduction}
\input{sections/analysis}
\input{sections/approach}
\input{sections/experiments}

\FloatBarrier
\input{sections/related_work}
\input{sections/conclusion}
\FloatBarrier
\label{main-text-end}
\input{sections/statements}
\section*{Acknowledgements}
This work is supported by Zhongguancun Academy (Grant No. XTS0043) and the Key Research and Development Program of Anhui Province, China (Grant No. 202423k09020030).
\bibliography{references_submission}
\bibliographystyle{iclr2027_conference}
\clearpage
\appendix
\makeatletter\setlength{\@fptop}{0pt}\makeatother
\input{appendices/additional_results}
\input{appendices/protocol}
\FloatBarrier
\input{appendices/implementation}
\FloatBarrier
\input{appendices/mathematical_proofs}
\end{document}

%% file: sections/abstract.tex
\begin{abstract}
Large Vision-Language Models (LVLMs) combine visual understanding with language
generation, yet hallucinated responses continue to limit their reliability.
Recent studies show that these errors persist even when attention
concentrates on relevant visual regions. This raises a question:
\textbf{why does attending to the right location still lead to an incorrect answer?}
We investigate how visual tokens within these regions affect competing
answer candidates. Our analysis reveals
\textbf{Competitive Evidence Imbalance}:
(1) Visual tokens within relevant regions provide conflicting evidence,
with a substantial share favoring competing answers over the correct one.
(2) Tokens favoring the correct answer support it either directly or
indirectly by suppressing competing answers. We call the latter
\textbf{Inhibitory Support Tokens}, whose average count and regional
proportion are markedly lower in hallucinated answers despite substantial
remaining direct support.
Motivated by this finding, we introduce Suppression-prioritized Evidence
for Answer Recalibration (SPEAR), a training-free inference method.
SPEAR proposes a relevant region from attention, prioritizes inhibitory
support tokens while retaining direct support and opposing effects, and
aggregates their signed responses to calibrate candidate probabilities
under a bounded distributional change. Experiments show improved object
hallucination mitigation, compositional discrimination, open-ended answer
quality, and aggregate visual perception. These results highlight the
value of using visual evidence to suppress competing answers as well as
support plausible ones.
\end{abstract}

%% file: sections/introduction.tex
\section{Introduction}
\label{sec:introduction}

Large Vision-Language Models (LVLMs) perform strongly in image captioning,
visual question answering, and multimodal reasoning
\citep{radford2021learningtransferablevisualmodels,li2023blip2bootstrappinglanguageimagepretraining,liu2023visualinstructiontuning,lu2023ziya,tian2025computed}.
Yet they still hallucinate objects, attributes, and relations absent from the image
\citep{rohrbach-etal-2018-object,liu2024bootstrapping,bai2025hallucinationmultimodallargelanguage}.
These errors undermine deployment reliability when visual outputs guide downstream decisions,
including on resource-limited edge devices
\citep{yao2025efficientedge}.

To explore why LVLMs hallucinate, existing studies examine language priors and gradual visual information loss
\citep{leng2024vcd,li2025vista}, as well as fine-grained perception and
token-level image--text alignment \citep{qin2022reinforced,dai2023plausible,wang2023improving,fu2023learning,chen2024halc}.
Existing approaches to mitigating these hallucinations rely on
visual alignment, preference learning, and
inference-time visual or distributional adjustments
\citep{sun2023aligninglargemultimodalmodels,leng2024vcd,huang2024opera,yang2026lead}.
In particular, region magnification and selective reinforcement strengthen the use of relevant visual content
\citep{jin2024improving,mao2026magnifyingglassadaptiveperception,zhu2026air,ren2026age}.
However, recent studies show that hallucinations persist even when attention
concentrates on answer-relevant regions
\citep{zhang2025knowwhere,zhang2026p2dpo}.
This observation motivates a research question: why does an LVLM still produce an incorrect answer when it attends to the correct image region?

In this paper, we investigate how regional visual tokens, the model's spatial image representations,
affect candidates for the next text token.
We propose $\Gamma$ to measure a candidate's local response as an attention
head's output shifts toward one visual token. It measures the initial rate at which
the candidate's logit changes relative to the weighted mean logit.
For two candidates, $\Delta\Gamma$ measures the resulting change in their
logit margin, the difference between their prediction scores before softmax.
On annotated TextVQA regions, increasing attention to evidence favoring the
correct candidate sometimes weakens its advantage by displacing more
discriminative evidence. Further analysis
reveals competing token effects within the same region: a substantial
share favors an incorrect competitor (Figure \ref{fig:teaser}).
Four roles distinguish direct support for the correct token, stronger suppression
of its competitor, larger gains for the competitor when both scores rise, and
other effects favoring the competitor. We call the second group \textbf{inhibitory support tokens}. Our experiments show that inhibitory
support tokens decline in mean count and regional proportion in incorrect
answers across three models, despite substantial direct support.
Forward perturbations verify their suppressive effect, and removing these
tokens reduces complete-answer scores, supporting their role in correct answering.
We term this conflict and diminished inhibitory support
\textbf{competitive evidence imbalance}.

To address this imbalance, we propose Suppression-prioritized Evidence
for Answer Recalibration (SPEAR) for training-free inference.
Attention proposes a compact region for response computation.
SPEAR prioritizes suppression alongside direct support for both candidates.
Signed responses guide bounded probability calibration, connecting competitor
suppression to answer selection.
Benchmarks show gains in hallucination mitigation, compositional
discrimination, answer quality, and aggregate perception.
We summarize our primary contributions as follows:
\begin{itemize}
 \item We propose interpretable candidate-specific responses that connect token effects to relative answer preference and explain
 the net effect of regional visual emphasis.
 \item We find competitive evidence imbalance in three models: some regional tokens favor competing candidates, and inhibitory support counts and proportions fall in errors despite substantial direct support.
 \item We propose SPEAR for suppression-prioritized, constrained candidate calibration and evaluate it across
 hallucination and multimodal capability benchmarks.
\end{itemize}

%% file: sections/analysis.tex
\section{Analysis and Motivation}
\label{sec:analysis}

\subsection{Hallucinations Despite Relevant Regional Attention}
\label{sec:attention-analysis}\label{sec:analysis-setup}

We analyze TextVQA, a visual question-answering dataset requiring image
text recognition \citep{singh2019vqamodelsread}, using its manually annotated
answer-region extension \citep{zhang2025knowwhere}.\footnote{\url{https://huggingface.co/datasets/jrzhang/TextVQA_GT_bbox}}
For Qwen3-VL-2B, Ministral-3-3B, and LLaVA-OneVision-1.5-4B, we extract
layer/head attention on 1,000 fixed questions. For each question, we analyze the start of the extracted answer for a correct
response or the first token that diverges from the reference answers for an error. Mean attention per token compares the visual
token set $\mathcal R$ inside the annotated reference region with ten
equal-sized background sets; head averages reveal layerwise concentration
(Appendix \ref{app:protocol}).

\begin{figure}[t]
 \setlength{\abovecaptionskip}{7pt}
 \centering
 \includegraphics[width=5.30in]{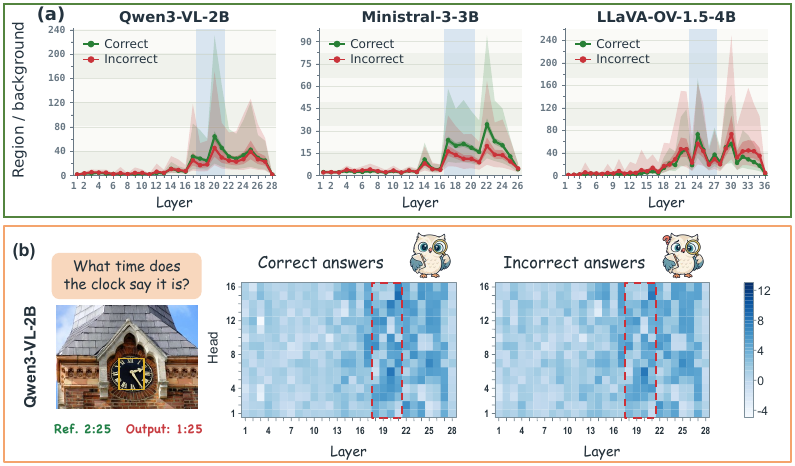}
 \caption{\textbf{Incorrect answers retain regional attention.}
 (a) Regional/background geometric mean ratios; light/dark bands show
 interquartile ranges across questions/95\% confidence intervals of the means. Green/red:
 correct/incorrect; blue: layer windows. (b) Clock error and Qwen
 cohort means: $\log_2$ head density ratios (shared scale).
 Red: 18--21; gold: reference box; OV: OneVision
 (Appendix \ref{app:additional-mechanisms}).}
 \label{fig:attention}
\end{figure}

Across all three models, Figure \ref{fig:attention}(a) shows greater
attention density in the annotated region than in the background for
correct and incorrect answers across broad depth ranges, reaching tens of
times in middle-to-late layers. Figure \ref{fig:attention}(b)
shows an incorrect clock answer with attention on the annotated region;
the accompanying group-mean head maps reinforce this concentration at
later depths. These errors motivate tracing token effects within the attended region.

\subsection{Candidate-specific Visual Responses}
\label{sec:candidate-effects}

An attention head combines token value vectors into a weighted sum, its output.
To measure how one visual token affects the next prediction, we shift the head
output toward that token's value and track the change in each candidate's score.
Prior work uses attention and gradient signals to analyze hallucination and guide
inference \citep{huang2024opera,zhang2026saliency}.

At a fixed decoding step, let $z_c$ denote the logit of text token $c$, its
score before softmax. The $K=8$ tokens with the highest logits form the
candidate set $\mathcal C$ (Appendix \ref{app:topk-coverage}).
For one layer and attention head, let $\boldsymbol o$ be the original head
output and $\boldsymbol v_j$ the value of visual token $j$. We shift the
output along $\boldsymbol o(t)=\boldsymbol o+t(\boldsymbol v_j-\boldsymbol o)$,
where $t=0$ gives the original logits and $z_c(t)$ denotes the logit after
a shift of size $t$. To measure a candidate's change relative to the others,
we fix $\mathcal C$ and its initial softmax probabilities $\pi_k$ and define
the \textbf{candidate-centered score}
\begin{equation}
 \pi_c=\frac{\exp z_c(0)}{\sum_{k\in\mathcal C}\exp z_k(0)}
 \quad(c\in\mathcal C),\qquad
 m_c(t)=z_c(t)-\sum_{k\in\mathcal C}\pi_k z_k(t)
 \label{eq:frozen-candidate-score}
\end{equation}
Subtracting the weighted mean removes any logit change shared by all candidates.

The \textbf{candidate response} $\Gamma_j(c)$ is the initial rate of change
of this score along the shift toward token $j$. With the gradient taken
with respect to the head output, this derivative is
\begin{equation}
 \Gamma_j(c)=\left.\frac{d m_c(t)}{dt}\right|_{t=0}
 =\left\langle\nabla_{\boldsymbol o}m_c,\,\boldsymbol v_j-\boldsymbol o\right\rangle
 \label{eq:raw-candidate-response}
\end{equation}
For $c\in\mathcal C$, this is the initial rate of change of its log probability
within $\mathcal C$, so a positive response makes $c$ more probable as the
shift begins (Appendix \ref{app:local-response}).

Let $g$ be a token that extends the generated prefix toward a reference answer and $r$ the
competing token. For correct answers, $g$ is the generated token and $r$ a
high-ranked incompatible token. For errors, $r$ is the generated token and
$g$ the highest-ranked compatible token (Appendix \ref{app:answer-response-protocol}).

The \textbf{logit margin} $z_g-z_r$ compares their scores. The shared center
cancels when we subtract their responses, giving the \textbf{pairwise response}
\begin{equation}
 \Delta\Gamma_j(g,r)=\Gamma_j(g)-\Gamma_j(r)
 =\left.\frac{d[z_g(t)-z_r(t)]}{dt}\right|_{t=0}
 \label{eq:pair-response-derivation}
\end{equation}
A positive value means that shifting the head output toward visual token $j$
raises the reference token's logit relative to the competing token's logit.

\input{sections/evidence_competition_figure}

\subsection{Visual Emphasis and Evidence Competition}
\label{sec:replacement-cost}\label{sec:candidate-roles}

\paragraph{Effects of Visual Emphasis.}
We test whether greater attention to a selected set of regional tokens,
the target, improves discrimination. We shift attention toward this target, keeping each head's
total weight on region tokens and its weights outside fixed
(Appendix \ref{app:regional-intervention}). $J_{\rm target}$ and $J_{\rm base}$
sum the same responses $\Delta\Gamma(g,r)$ over tokens and heads using the target
and original weights, respectively. Their difference $J_{\rm net}=J_{\rm target}-J_{\rm base}$
gives the initial rate of change in $z_g-z_r$ (Proposition \ref{prop:regional-response}).
Even when the target favors $g$, shifting attention toward it initially narrows the margin
if the tokens losing attention favor $g$ more strongly.

{\spaceskip=2.35pt plus 1.1pt minus 1.1pt\relax\looseness=-1
Appendix Figure \ref{fig:replacement-cost} shows $J_{\rm target}>0$ with
$J_{\rm net}<0$ across three target rules and four depths in all three models.
At all three intervention strengths, the margin narrows on average across questions
in this group and widens in the group for which the initial responses predict a gain
(Appendix Figure \ref{fig:finite-emphasis}).\par}

\paragraph{Competitive Evidence Imbalance.}
\input{tables/diagnostic_roles}
For each visual token, we sum the signed responses over heads and average
over layers. The signs of $\Gamma(g)$ and $\Delta\Gamma(g,r)$ determine its role
for the candidate pair at that answer position, with tolerance $\delta=10^{-7}$.
In 69\%--80\% of positions, at least 5\% of regional tokens favor each candidate.
Table \ref{tab:diagnostic-roles} distinguishes direct support for $g$ (I),
stronger suppression of $r$ (II), a larger gain for $r$ when both scores rise
(III), and other effects favoring $r$ (IV).
$|\Delta\Gamma(g,r)|\leq\delta$ marks neutral comparisons.

Figure \ref{fig:candidate-roles} reveals the second feature:
\textbf{inhibitory support tokens} (role II) decline in incorrect answers.
In the original diagnostic cohort, mean count and regional proportion fall from
4.30 and 13.19\% to 0.40 and 0.62\% in Qwen, as also observed in Ministral and LLaVA (Appendix \ref{app:additional-mechanisms}).
We average each role's share of all tokens in $\mathcal R$ across questions.

A Role II token favors $g$ by suppressing $r$ more strongly.
The centered score of $g$ may fall or change little.
Qwen errors have 59.60\% direct support; role III declines in all models (Table \ref{tab:roles-full}).

\begin{figure}[t]
 \centering
 \includegraphics[width=\linewidth]{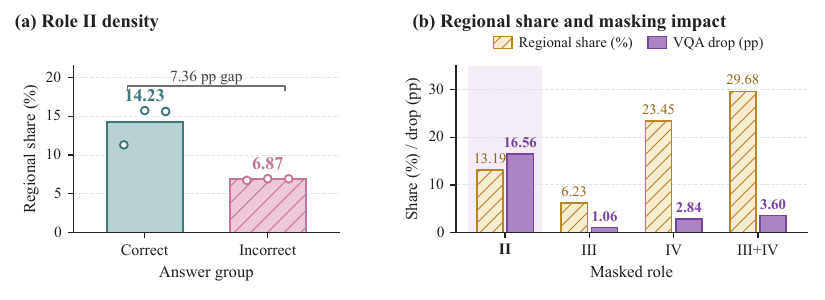}
 \caption{\textbf{Role II density and masking effects.} Qwen3-VL-2B on
 TextVQA. (a) Additional validation cohort: bars show means; circles show
 three draws of 100 correct/100 incorrect questions. (b) Hatched: mean regional shares in the original correct diagnostic
 cohort; solid: visual question answering (VQA) score drops in percentage
 points (pp). Shares use all regional tokens as denominator; unmasked score:
 100\% (Appendix \ref{app:role-ii-validation}).}
 \label{fig:role-ii-validation}
\end{figure}

\paragraph{Validating Inhibitory Support.}
In an additional 32-bit floating-point (FP32) evaluation, we perturb each regional
token from the same first-answer state. Role II lowers the competing token's probability
and increases the reference token's logit margin in 99.53\% of cases, averaged equally across questions
(Appendix Table \ref{tab:role-forward-validation}).
Three equal-sized draws from this cohort give mean densities of 14.23\% for correct and
6.87\% for incorrect answers (Figure \ref{fig:role-ii-validation}(a)).
On initially correct answers, blocking attention to Role II visual keys
and regenerating complete answers lowers VQA score from
100\% to 83.44\%. Masking the larger IV or III+IV sets causes smaller drops
(Figure \ref{fig:role-ii-validation}(b)).

The lower density of Role II tokens in incorrect answers and the drop in score
after masking motivate retaining a larger share of suppressive evidence.
At decoding time, either candidate may be correct, so SPEAR selects tokens that
suppress the top prediction as well as tokens that suppress the alternative.

%% file: sections/evidence_competition_figure.tex
\begin{figure}[!ht]
 \setlength{\abovecaptionskip}{7pt}
 \centering
 \includegraphics{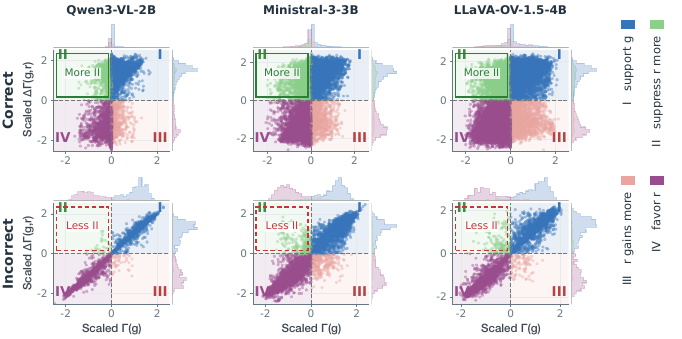}
 \caption{\textbf{Candidate competition within relevant regions.}
 Each point is a regional visual token. Horizontal: centered-score response
 for $g$; vertical: response of $z_g-z_r$. Columns/rows: models/correctness;
 colors: roles; frames: inhibitory support (II).
 Responses are scaled within each answer position. Histograms give each position equal weight
 (Appendix \ref{app:additional-mechanisms}).}
 \label{fig:candidate-roles}\label{fig:evidence-competition}
\end{figure}

%% file: tables/diagnostic_roles.tex
\begin{wraptable}{r}{2.68in}
\setlength{\abovecaptionskip}{0pt}\setlength{\belowcaptionskip}{10pt}
\caption{\textbf{Diagnostic token roles.} $g$: reference token;
$r$: competing token. Neutral tolerance: $\delta=10^{-7}$.}
\label{tab:diagnostic-roles}
\centering\fontsize{7.2}{8.6}\selectfont
\setlength{\tabcolsep}{3pt}\renewcommand{\arraystretch}{1.08}
\begin{tabularx}{\linewidth}{@{}Xcc@{}}
\toprule
Role & $\Gamma(g)$ & $\Delta\Gamma(g,r)$\\
\midrule
I: Direct support & $>\delta$ & $>\delta$\\
II: Inhibitory support & $\leq\delta$ & $>\delta$\\
III: Competitor gains more & $>\delta$ & $<-\delta$\\
IV: Competitor favored & $\leq\delta$ & $<-\delta$\\
\bottomrule
\end{tabularx}
\end{wraptable}

%% file: sections/approach.tex
\section{The SPEAR Approach}
\label{sec:approach}

SPEAR uses signed visual evidence to address competitive evidence imbalance
(Figure \ref{fig:method}). In the analysis, we use visual tokens from the annotated
region $\mathcal R$ to compare the reference token $g$ with the competing token $r$.
During decoding, SPEAR uses visual tokens from an attention-selected region
$\mathcal P$ to compare the top prediction with each of the other top-$K$ candidates.
Given the image, question, and generated prefix, it locates
this region, selects signed evidence for each candidate pair, and calibrates
the next-token distribution. The model parameters remain fixed.

\subsection{Attention-based Region Proposal}
\label{sec:proposal}

To reduce token-response computation, we first locate an answer-relevant
region and evaluate visual-token responses there. Figure \ref{fig:attention}
shows that middle-to-late attention concentrates on answer-relevant regions.
We use this attention to identify their visual tokens without region annotations,
averaging over the heads in a selected set of consecutive layers,
the layer window $\mathcal L$.

To test localization, we map selected tokens to TextVQA images and measure
annotated-region coverage and overall visual-token retention (Appendix Figure \ref{fig:proposal}).
To form the core, we take visual tokens in descending order of attention
until they cover at least 90\% of visual attention. We add their grid neighbors
above, below, left, and right to obtain $\mathcal P$
(Equation \ref{eq:proposal}). Across 908 analyzed Qwen predictions, the proposal covers
97.29\% of visual tokens in the annotated region while retaining 49.00\% overall,
focusing responses on relevant tokens and context.

\input{sections/method_overview}

\subsection{Candidate Evidence Construction}
\label{sec:role-selection}\label{sec:evidence-aggregation}

\paragraph{Suppression-prioritized Selection.}
SPEAR compares the highest-scoring candidate $b$ with each other candidate
$a$ in $\mathcal C$ using visual tokens in the proposed region $\mathcal P$.
Within each layer, we sum $\Gamma_j(c)$ over heads and take the root mean square across
candidates for each visual token. To compare layers, we divide the head-summed responses
by a shared scale based on the median of these magnitudes over visual tokens.
Averaging over the selected layers gives $G_j(c)$,
the normalized response of candidate $c$ to visual token $j$
(Appendix \ref{app:normalization}). The difference between candidates is
\begin{equation}
 D_j(a,b)=G_j(a)-G_j(b)
 \label{eq:method-normalization}
\end{equation}
We exclude neutral tokens with $|D_j(a,b)|\leq\delta$, where $\delta=10^{-7}$.
For the remaining tokens, a positive difference favors $a$ and a negative difference favors $b$.

We check $G_j(a)$ if the token favors $a$ and $G_j(b)$ if it favors $b$.
A response above $\delta$ means direct support for that candidate.
Otherwise, the favored response is at most $\delta$. The competitor's response is more
than $\delta$ lower and therefore negative, so the token favors the candidate by
suppressing its competitor. We rank tokens within each role by $|D_j(a,b)|$ and retain the top
5\% of the tokens in each direct-support role and the top 10\% in each suppression
role (Appendix \ref{app:implementation}).

\paragraph{Signed Evidence Aggregation.}
Within each layer, we weight each selected token's signed response difference
by its attention share in the entire proposed region and sum the contributions.
When layers favor different candidates, their positive and negative scores cancel to
some extent. The more they cancel, the less weight we assign to the average evidence
across layers (Appendix \ref{app:agreement}). The resulting evidence $e_a$ favors $a$ when
positive and $b$ when negative. Setting $e_b=0$ gives all candidates the same
reference for calibration.

\subsection{Constrained Candidate Calibration}
\label{sec:output-calibration}

Calibration uses the evidence vector $\boldsymbol e=(e_c)_{c\in\mathcal C}$
when any alternative has positive evidence. Otherwise it retains the original
distribution. Let $q_c$ be the original probability conditional on
$\mathcal C$, equal to $\pi_c$ at this generation step, and $q'_c$ its
calibrated value. A nonnegative update size $\eta$ controls the evidence contribution:
\begin{equation}
 q'_c=\frac{q_c\exp(\eta e_c)}{\sum_{k\in\mathcal C}q_k\exp(\eta e_k)}
 \label{eq:method-calibration}
\end{equation}
With $e_b=0$, the exact change in the log odds of $a$ relative to $b$ is
$\log(q'_a/q'_b)-\log(q_a/q_b)=\eta e_a$.
Thus positive $e_a$ increases $a$'s probability relative to $b$.
We restore the candidate set's original probability mass to obtain the
full-vocabulary distribution $\boldsymbol p'$, preserving every noncandidate
probability (Appendix \ref{app:calibration}).

To retain contextual linguistic preferences, we bound distributional
change using
$\eta\leq\eta_{\max}=1$ and the Kullback-Leibler (KL)
divergence $D_{\rm KL}(\boldsymbol q'\|\boldsymbol q)\leq\kappa=0.0025$,
where $\kappa$ is the allowed change in the conditional candidate distribution.
Bisection enforces the budget through monotonicity
(Proposition \ref{prop:kl-monotonicity}). The decoder uses $\boldsymbol p'$;
attention, values, and the key-value cache stay intact. Tokens alter later
prefixes. Appendices \ref{app:implementation} and \ref{app:mathematical-properties}
give the algorithm and proofs.

%% file: sections/method_overview.tex
\begin{figure}[!t]
 \setlength{\abovecaptionskip}{7pt}
 \centering
 \includegraphics[width=\linewidth]{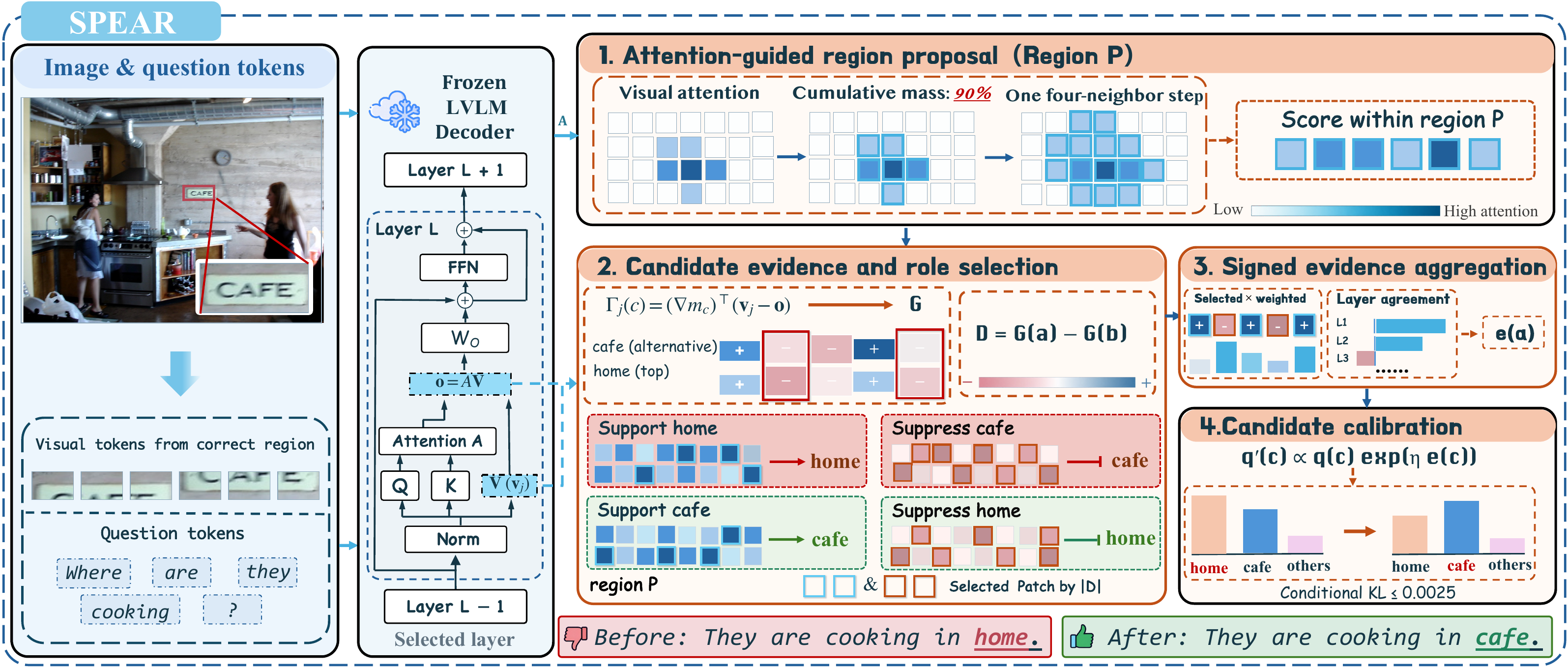}
 \caption{\textbf{Overview of SPEAR.} A frozen multimodal model supplies
 attention and candidate responses for region proposal, suppression-prioritized
 selection, signed aggregation, and constrained calibration.
 Example outputs and score bars are schematic.}
 \label{fig:method}
\end{figure}

%% file: sections/experiments.tex
\section{Experiments}
\label{sec:experiments}

\subsection{Experimental Setup}
\label{sec:experimental-setup}

\paragraph{Base Models and Baselines.}
We evaluate SPEAR on seven backbones: Qwen3-VL-2B/4B,
Ministral-3-3B/8B, LLaVA-OneVision-1.5-4B/8B, and Qwen3.5-2B
(Table \ref{tab:transfer-results}). On Qwen3-VL-2B-Instruct, we compare
against greedy, beam search, nucleus sampling, VCD, OPERA, HALC, IMCCD,
DeCo, LVLMs-Saliency, and HulluEdit, using their respective decoding
operations (Appendix \ref{app:baseline-settings}). Appendix Tables
\ref{tab:configuration} and \ref{tab:benchmark-counts} list SPEAR's parameters
and benchmark sample counts.

\paragraph{Evaluation Benchmarks and Metrics.}
We use Polling-based Object Probing
Evaluation (POPE) on Common Objects in Context (COCO) and GQA images
\citep{li-etal-2023-evaluating,lin2014coco,hudson2019gqa}, Caption Hallucination
Assessment with Image Relevance (CHAIR) \citep{rohrbach-etal-2018-object},
AMBER \citep{wang2024amber}, the Multimodal Large Language Model Evaluation
(MME) benchmark \citep{fu2025mmecomprehensiveevaluationbenchmark},
Attribution, Relation, and Order (ARO) evaluation
\citep{yuksekgonul2023aro}, and MMHal-Bench
\citep{sun2023aligninglargemultimodalmodels}. We report POPE accuracy/F1,
CHAIR sentence/instance rates with up to 256 new tokens, and benchmark-specific
capability scores (Appendix \ref{app:full-evaluation}). MMHal-Bench responses
are scored by GPT-5.6 Terra through the OpenRouter API.\footnote{\url{https://openrouter.ai/}}

\subsection{Hallucination Mitigation and Answer Quality}
\label{sec:main-results}

\input{tables/main_hallucination}
Table \ref{tab:hallucination-results} shows that SPEAR exceeds greedy in
POPE accuracy on every COCO/GQA subset and leads most settings, supporting
reliable judgments under random, popular, and adversarial distractors.
It leads or ties for best F1 across COCO subsets and leads GQA random/popular.
On CHAIR, SPEAR achieves the lowest instance-level rate and the
second-lowest sentence-level rate after HALC. Candidate recalibration
reduces unsupported object mentions and improves object verification.

\input{tables/transfer}

SPEAR improves all eight metrics across seven 2B--8B backbones
(Table \ref{tab:transfer-results}). Adversarial POPE accuracy gains
3.93--10.95 percentage points, with lower CHAIR rates throughout.
MME improves perception and cognition; AMBER gains 4.05--6.25 points.

\input{tables/main_capabilities}

\begin{figure*}[!t]
 \centering\includegraphics[width=\textwidth]{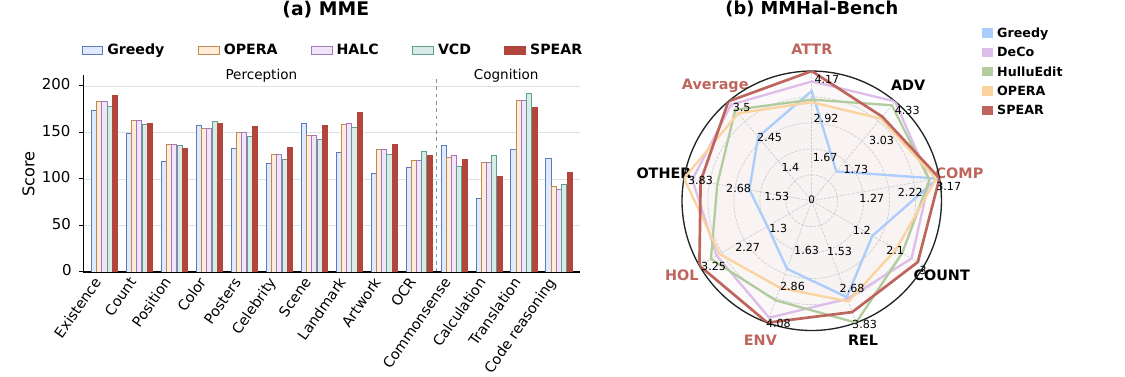}
 \caption{\textbf{MME and MMHal-Bench results on Qwen3-VL-2B.}
 (a) MME scores; dashes separate perception/cognition. (b) MMHal category/average
 scores; radial axes span zero to each all-method maximum, with raw ticks.
 Red: SPEAR's best scores, including ties. Panels show greedy, SPEAR,
 and the top three named baselines by aggregate score.}
 \label{fig:benchmark-profiles}\label{fig:mme-categories}\label{fig:mmhal-radar}
\end{figure*}

\subsection{Multimodal Capability and Compositional Reasoning}
\label{sec:capabilities}

SPEAR leads MME total and perception. Gains over greedy include existence and text translation
(Figure \ref{fig:benchmark-profiles}(a)). Cognition gains support broader
visual understanding.

SPEAR improves all ARO accuracies over greedy and leads relation/attribute
discrimination, with gains in word-order judgments. It leads AMBER score and
generative CHAIR and ties best discriminative accuracy/F1.
Cover measures retained objects.

SPEAR improves every MMHal-Bench category over greedy and leads average,
attribute, comparison, environment, and holistic scores
(Figure \ref{fig:benchmark-profiles}(b)). Hallucination rates fall as
open-ended answer quality improves. Appendix Table \ref{tab:mmhal-summary}
compares both metrics.

\input{tables/ablation_pair}

\subsection{Component Ablations}
\label{sec:ablations}

Table \ref{tab:ablation-results} tests suppression priority and signed evidence
on two backbones. Equal-rate selection matches SPEAR's count per candidate
pair and within-role $|D|$ ranking (Appendix \ref{app:matched-count}).
SPEAR leads POPE F1 and CHAIR on both models. Against equal-rate selection,
instance-level hallucination falls
from 7.57\% to 5.52\% on Qwen3-VL-2B and from 5.63\% to 5.06\% on
LLaVA-OneVision-1.5-4B: prioritizing suppression improves the comparison
at matched counts.

Removing suppression raises instance-level hallucination to 8.54\% and
8.63\%, consistent with weakened competitor constraints. Positive-only
selection also underperforms. It keeps only evidence favoring the alternative. Both directions let SPEAR weigh corrections
against evidence for the original answer, supporting signed aggregation
with suppression priority.

\input{tables/suppression_controls}

\paragraph{Matched Selection Counts.}
Direct-support replacement retains SPEAR's support selections and fills suppression
slots with the highest-ranked unused support tokens, subject to availability.
At fixed settings, SPEAR lowers CHAIR-I by 3.00/3.59 points on Qwen/LLaVA
(Table \ref{tab:suppression-controls}).

\paragraph{Support and Suppression Balance.}
On Qwen CHAIR-500, reallocating 10\%--50\% of the quota from lower-ranked
support to the highest-ranked unused suppression tokens raises both CHAIR
rates and reduces object recall at fixed total count (Table \ref{tab:suppression-reallocation}).
Retaining direct support helps preserve object coverage alongside suppression.

\subsection{Hyperparameter Sensitivity}
\label{sec:hyperparameters}

Table \ref{tab:hyperparameters} reports two seven-point scans on CHAIR-500.
Retention scans support fraction $f$ with suppression
$\min(2f,1)$. Rates reach a minimum at $f=0.05$ and fluctuate upward at larger fractions. Larger $|D|$-ranked quotas admit weaker
comparisons, favoring compact selection.

Calibration rates are lowest at $\kappa=0.0025$.
Smaller budgets limit shifts toward supported alternatives.
Larger budgets amplify those shifts from the same evidence. Higher rates at both ends favor moderate recalibration. Retention
selects responses; the budget controls probability shifts.

\input{sections/layer_efficiency_results}

%% file: tables/main_hallucination.tex
\begin{table}[!t]
\caption{\textbf{Comparison on POPE-COCO, POPE-GQA, and CHAIR.}
CHAIR: up to 256 new tokens; $C_S$/$C_I$: percentages of captions with hallucinated objects/hallucinated object mentions (lower is better). Parentheses: percentage-point changes from greedy. Best: \textbf{bold}; second-best: \underline{underlined}.
}
\label{tab:hallucination-results}
\centering\fontsize{7.1}{8}\selectfont\setlength{\tabcolsep}{.35pt}
\renewcommand{\arraystretch}{1.17}
\begin{tabularx}{\linewidth}{@{}p{1.53in}
 *{4}{>{\hsize=.9923077\hsize\linewidth=\hsize\centering\arraybackslash}X}
 >{\hsize=1.1\hsize\linewidth=\hsize\centering\arraybackslash}X
 *{9}{>{\hsize=.9923077\hsize\linewidth=\hsize\centering\arraybackslash}X}@{}}
\toprule
 & \multicolumn{6}{c}{\textbf{POPE-COCO}} & \multicolumn{6}{c}{\textbf{POPE-GQA}} & \multicolumn{2}{c}{\textbf{CHAIR}}\\
\cmidrule(lr){2-7}\cmidrule(lr){8-13}\cmidrule(lr){14-15}
 & \multicolumn{2}{c}{Random} & \multicolumn{2}{c}{Popular} & \multicolumn{2}{c}{Adversarial}
 & \multicolumn{2}{c}{Random} & \multicolumn{2}{c}{Popular} & \multicolumn{2}{c}{Adversarial} & & \\
\cmidrule(lr){2-3}\cmidrule(lr){4-5}\cmidrule(lr){6-7}\cmidrule(lr){8-9}\cmidrule(lr){10-11}\cmidrule(lr){12-13}
Method & Acc$\uparrow$ & F1$\uparrow$ & Acc$\uparrow$ & F1$\uparrow$ & Acc$\uparrow$ & F1$\uparrow$
 & Acc$\uparrow$ & F1$\uparrow$ & Acc$\uparrow$ & F1$\uparrow$ & Acc$\uparrow$ & F1$\uparrow$ & $C_S\downarrow$ & $C_I\downarrow$\\
\midrule
\rowcolor{greedyrow}Greedy & 85.67 & 86.63 & 81.11 & 83.06 & 76.18 & 79.52 & 87.51 & 92.06 & 83.53 & 89.92 & 80.86 & 86.53 & 39.80 & 12.18\\
Beam search & 85.77 & 86.75 & 81.21 & 83.18 & 76.28 & 79.64 & 87.52 & 92.07 & 83.54 & 89.93 & 80.87 & 87.54 & 39.80 & 11.97\\
Nucleus sampling & 85.80 & 86.80 & 80.90 & 83.00 & 76.03 & 79.56 & 87.29 & 91.94 & 83.29 & 89.68 & 80.63 & 88.40 & 40.60 & 12.91\\
\midrule[.8pt]
VCD {\fontsize{6.7}{7.3}\selectfont\citet{leng2024vcd}} & 89.53 & \underline{89.40} & 87.57 & \underline{87.56} & 85.67 & \underline{85.83} & 90.81 & 93.81 & 86.30 & 91.04 & 82.30 & 88.81 & 38.40 & 8.58\\
OPERA {\fontsize{6.7}{7.3}\selectfont\citet{huang2024opera}} & 89.28 & 88.85 & 87.07 & 86.80 & 85.80 & 85.47 & 90.71 & 93.61 & 85.66 & 90.66 & 81.80 & 88.46 & 34.40 & 6.99\\
HALC {\fontsize{6.7}{7.3}\selectfont\citet{chen2024halc}} & 89.45 & 88.85 & 87.23 & 86.78 & 85.83 & 84.72 & 90.66 & 93.57 & 85.64 & 90.63 & 81.78 & 88.43 & \textbf{22.80} & 6.80\\
IMCCD {\fontsize{6.7}{7.3}\selectfont\citet{li2025imccd_v2}} & \underline{90.73} & \textbf{91.21} & \underline{87.63} & 87.33 & 85.67 & \textbf{86.92} & \textbf{92.82} & \underline{94.23} & \underline{86.43} & \underline{91.15} & \underline{82.51} & \textbf{90.25} & 40.80 & 8.87\\
DeCo {\fontsize{6.7}{7.3}\selectfont\citet{wang2025deco}} & 89.26 & 89.32 & 86.93 & 86.88 & 85.47 & 85.53 & 91.19 & 93.95 & 86.06 & 90.94 & 82.06 & \underline{89.29} & 36.80 & \underline{6.61}\\
LVLMs-Saliency {\fontsize{6.7}{7.3}\selectfont\citet{zhang2026saliency}} & 89.65 & 89.36 & 86.97 & 86.61 & 85.97 & 85.55 & 90.04 & 93.15 & 85.18 & 90.30 & 81.34 & 88.17 & 37.20 & 8.52\\
HulluEdit {\fontsize{6.7}{7.3}\selectfont\citet{lin2026hulluedit}} & 89.92 & 88.95 & 87.57 & 86.81 & \underline{86.03} & 85.70 & 90.87 & 93.59 & 85.81 & 90.62 & 81.88 & 88.43 & 34.80 & 6.80\\
\midrule[.8pt]
\rowcolor{oursrow}\raisebox{3pt}{\textbf{SPEAR (Ours)}} & \shortstack{\textbf{91.77}\\[-.4pt]{\fontsize{6.1}{6.8}\selectfont\textcolor{resultgain}{(+6.10)}}} & \shortstack{\textbf{91.21}\\[-.4pt]{\fontsize{6.1}{6.8}\selectfont\textcolor{resultgain}{(+4.58)}}} & \shortstack{\textbf{88.93}\\[-.4pt]{\fontsize{6.1}{6.8}\selectfont\textcolor{resultgain}{(+7.82)}}} & \shortstack{\textbf{88.54}\\[-.4pt]{\fontsize{6.1}{6.8}\selectfont\textcolor{resultgain}{(+5.48)}}} & \shortstack{\textbf{87.13}\\[-.4pt]{\fontsize{6.1}{6.8}\selectfont\textcolor{resultgain}{(+10.95)}}} & \shortstack{\textbf{86.92}\\[-.4pt]{\fontsize{6.1}{6.8}\selectfont\textcolor{resultgain}{(+7.40)}}} & \shortstack{\underline{92.81}\\[-.4pt]{\fontsize{6.1}{6.8}\selectfont\textcolor{resultgain}{(+5.30)}}} & \shortstack{\textbf{95.44}\\[-.4pt]{\fontsize{6.1}{6.8}\selectfont\textcolor{resultgain}{(+3.38)}}} & \shortstack{\textbf{87.57}\\[-.4pt]{\fontsize{6.1}{6.8}\selectfont\textcolor{resultgain}{(+4.04)}}} & \shortstack{\textbf{92.38}\\[-.4pt]{\fontsize{6.1}{6.8}\selectfont\textcolor{resultgain}{(+2.46)}}} & \shortstack{\textbf{83.73}\\[-.4pt]{\fontsize{6.1}{6.8}\selectfont\textcolor{resultgain}{(+2.87)}}} & \shortstack{88.73\\[-.4pt]{\fontsize{6.1}{6.8}\selectfont\textcolor{resultgain}{(+2.20)}}} & \shortstack{\underline{30.80}\\[-.4pt]{\fontsize{6.1}{6.8}\selectfont\textcolor{resultgain}{(-9.00)}}} & \shortstack{\textbf{5.52}\\[-.4pt]{\fontsize{6.1}{6.8}\selectfont\textcolor{resultgain}{(-6.66)}}}\\
\bottomrule\end{tabularx}\end{table}

%% file: tables/transfer.tex
\begin{table}[!t]
\caption{\textbf{Cross-model results.} POPE-COCO: adversarial.
Blue rows/bold values: SPEAR; green: changes from base.
$C_S$/$C_I$: sentence/instance hallucination (\%); OV: OneVision.}
\label{tab:transfer-results}
\centering\fontsize{7.1}{8}\selectfont\setlength{\tabcolsep}{1.2pt}
\renewcommand{\arraystretch}{1.04}
\begin{tabular}{@{}lrrrrrrrr@{}}
\toprule
 & \multicolumn{2}{c}{\textbf{POPE-COCO}} & \multicolumn{2}{c}{\textbf{CHAIR}}
 & \multicolumn{3}{c}{\textbf{MME}} & \multicolumn{1}{@{}c@{}}{\textbf{AMBER}}\\
\cmidrule(lr){2-3}\cmidrule(lr){4-5}\cmidrule(lr){6-8}\cmidrule(lr){9-9}
Model & \makebox[2.25em][c]{Acc$\uparrow$}\,\makebox[22pt][r]{}
 & \makebox[2.25em][c]{F1$\uparrow$}\,\makebox[19pt][r]{}
 & \makebox[2.25em][c]{$C_S\downarrow$}\,\makebox[17.1pt][r]{}
 & \makebox[2.25em][c]{$C_I\downarrow$}\,\makebox[17.1pt][r]{}
 & \makebox[3.25em][c]{Total$\uparrow$}\,\makebox[24.5pt][r]{}
 & \makebox[3.25em][c]{Perception$\uparrow$}\,\makebox[24.5pt][r]{}
 & \makebox[2.75em][c]{Cognition$\uparrow$}\,\makebox[24.5pt][r]{}
 & \makebox[2.25em][c]{Score$\uparrow$}\,\makebox[19pt][r]{}\\
\midrule
Qwen3-VL-2B & 76.18\,\makebox[22pt][r]{} & 79.52\,\makebox[19pt][r]{} & 39.80\,\makebox[17.1pt][r]{} & 12.18\,\makebox[17.1pt][r]{} & 1825.18\,\makebox[24.5pt][r]{} & 1355.81\,\makebox[24.5pt][r]{} & 469.37\,\makebox[24.5pt][r]{} & 86.00\,\makebox[19pt][r]{}\\
\rowcolor{oursrow}\hspace{.5em}\textbf{+ SPEAR} & \textbf{87.13}\,\makebox[22pt][r]{{\fontsize{6.1}{7}\selectfont\textcolor{resultgain}{(+10.95)}}} & \textbf{86.92}\,\makebox[19pt][r]{{\fontsize{6.1}{7}\selectfont\textcolor{resultgain}{(+7.40)}}} & \textbf{30.80}\,\makebox[17.1pt][r]{{\fontsize{6.1}{7}\selectfont\textcolor{resultgain}{(-9.00)}}} & \textbf{5.52}\,\makebox[17.1pt][r]{{\fontsize{6.1}{7}\selectfont\textcolor{resultgain}{(-6.66)}}} & \textbf{2034.51}\,\makebox[24.5pt][r]{{\fontsize{6.1}{7}\selectfont\textcolor{resultgain}{(+209.33)}}} & \textbf{1526.30}\,\makebox[24.5pt][r]{{\fontsize{6.1}{7}\selectfont\textcolor{resultgain}{(+170.49)}}} & \textbf{508.21}\,\makebox[24.5pt][r]{{\fontsize{6.1}{7}\selectfont\textcolor{resultgain}{(+38.84)}}} & \textbf{92.25}\,\makebox[19pt][r]{{\fontsize{6.1}{7}\selectfont\textcolor{resultgain}{(+6.25)}}}\\
\addlinespace[.5pt]
Qwen3-VL-4B & 83.93\,\makebox[22pt][r]{} & 83.45\,\makebox[19pt][r]{} & 37.20\,\makebox[17.1pt][r]{} & 9.02\,\makebox[17.1pt][r]{} & 2127.51\,\makebox[24.5pt][r]{} & 1551.22\,\makebox[24.5pt][r]{} & 576.29\,\makebox[24.5pt][r]{} & 87.40\,\makebox[19pt][r]{}\\
\rowcolor{oursrow}\hspace{.5em}\textbf{+ SPEAR} & \textbf{89.00}\,\makebox[22pt][r]{{\fontsize{6.1}{7}\selectfont\textcolor{resultgain}{(+5.07)}}} & \textbf{88.50}\,\makebox[19pt][r]{{\fontsize{6.1}{7}\selectfont\textcolor{resultgain}{(+5.05)}}} & \textbf{29.40}\,\makebox[17.1pt][r]{{\fontsize{6.1}{7}\selectfont\textcolor{resultgain}{(-7.80)}}} & \textbf{5.42}\,\makebox[17.1pt][r]{{\fontsize{6.1}{7}\selectfont\textcolor{resultgain}{(-3.60)}}} & \textbf{2365.55}\,\makebox[24.5pt][r]{{\fontsize{6.1}{7}\selectfont\textcolor{resultgain}{(+238.04)}}} & \textbf{1715.91}\,\makebox[24.5pt][r]{{\fontsize{6.1}{7}\selectfont\textcolor{resultgain}{(+164.69)}}} & \textbf{649.64}\,\makebox[24.5pt][r]{{\fontsize{6.1}{7}\selectfont\textcolor{resultgain}{(+73.35)}}} & \textbf{93.00}\,\makebox[19pt][r]{{\fontsize{6.1}{7}\selectfont\textcolor{resultgain}{(+5.60)}}}\\
\midrule
Ministral-3-3B & 80.40\,\makebox[22pt][r]{} & 78.40\,\makebox[19pt][r]{} & 36.80\,\makebox[17.1pt][r]{} & 9.03\,\makebox[17.1pt][r]{} & 1084.17\,\makebox[24.5pt][r]{} & 863.33\,\makebox[24.5pt][r]{} & 220.84\,\makebox[24.5pt][r]{} & 84.40\,\makebox[19pt][r]{}\\
\rowcolor{oursrow}\hspace{.5em}\textbf{+ SPEAR} & \textbf{85.37}\,\makebox[22pt][r]{{\fontsize{6.1}{7}\selectfont\textcolor{resultgain}{(+4.97)}}} & \textbf{83.24}\,\makebox[19pt][r]{{\fontsize{6.1}{7}\selectfont\textcolor{resultgain}{(+4.84)}}} & \textbf{31.40}\,\makebox[17.1pt][r]{{\fontsize{6.1}{7}\selectfont\textcolor{resultgain}{(-5.40)}}} & \textbf{6.20}\,\makebox[17.1pt][r]{{\fontsize{6.1}{7}\selectfont\textcolor{resultgain}{(-2.83)}}} & \textbf{1426.68}\,\makebox[24.5pt][r]{{\fontsize{6.1}{7}\selectfont\textcolor{resultgain}{(+342.51)}}} & \textbf{1134.54}\,\makebox[24.5pt][r]{{\fontsize{6.1}{7}\selectfont\textcolor{resultgain}{(+271.21)}}} & \textbf{292.14}\,\makebox[24.5pt][r]{{\fontsize{6.1}{7}\selectfont\textcolor{resultgain}{(+71.30)}}} & \textbf{88.50}\,\makebox[19pt][r]{{\fontsize{6.1}{7}\selectfont\textcolor{resultgain}{(+4.10)}}}\\
\addlinespace[.5pt]
Ministral-3-8B & 83.47\,\makebox[22pt][r]{} & 81.41\,\makebox[19pt][r]{} & 32.80\,\makebox[17.1pt][r]{} & 7.99\,\makebox[17.1pt][r]{} & 1397.71\,\makebox[24.5pt][r]{} & 1030.98\,\makebox[24.5pt][r]{} & 366.73\,\makebox[24.5pt][r]{} & 86.60\,\makebox[19pt][r]{}\\
\rowcolor{oursrow}\hspace{.5em}\textbf{+ SPEAR} & \textbf{87.40}\,\makebox[22pt][r]{{\fontsize{6.1}{7}\selectfont\textcolor{resultgain}{(+3.93)}}} & \textbf{86.32}\,\makebox[19pt][r]{{\fontsize{6.1}{7}\selectfont\textcolor{resultgain}{(+4.91)}}} & \textbf{28.20}\,\makebox[17.1pt][r]{{\fontsize{6.1}{7}\selectfont\textcolor{resultgain}{(-4.60)}}} & \textbf{5.20}\,\makebox[17.1pt][r]{{\fontsize{6.1}{7}\selectfont\textcolor{resultgain}{(-2.79)}}} & \textbf{1748.46}\,\makebox[24.5pt][r]{{\fontsize{6.1}{7}\selectfont\textcolor{resultgain}{(+350.75)}}} & \textbf{1289.89}\,\makebox[24.5pt][r]{{\fontsize{6.1}{7}\selectfont\textcolor{resultgain}{(+258.91)}}} & \textbf{458.57}\,\makebox[24.5pt][r]{{\fontsize{6.1}{7}\selectfont\textcolor{resultgain}{(+91.84)}}} & \textbf{91.85}\,\makebox[19pt][r]{{\fontsize{6.1}{7}\selectfont\textcolor{resultgain}{(+5.25)}}}\\
\midrule
LLaVA-OV-1.5-4B & 83.63\,\makebox[22pt][r]{} & 83.00\,\makebox[19pt][r]{} & 32.00\,\makebox[17.1pt][r]{} & 7.77\,\makebox[17.1pt][r]{} & 1690.62\,\makebox[24.5pt][r]{} & 1209.66\,\makebox[24.5pt][r]{} & 480.96\,\makebox[24.5pt][r]{} & 87.30\,\makebox[19pt][r]{}\\
\rowcolor{oursrow}\hspace{.5em}\textbf{+ SPEAR} & \textbf{88.07}\,\makebox[22pt][r]{{\fontsize{6.1}{7}\selectfont\textcolor{resultgain}{(+4.44)}}} & \textbf{87.42}\,\makebox[19pt][r]{{\fontsize{6.1}{7}\selectfont\textcolor{resultgain}{(+4.42)}}} & \textbf{26.20}\,\makebox[17.1pt][r]{{\fontsize{6.1}{7}\selectfont\textcolor{resultgain}{(-5.80)}}} & \textbf{5.06}\,\makebox[17.1pt][r]{{\fontsize{6.1}{7}\selectfont\textcolor{resultgain}{(-2.71)}}} & \textbf{2143.86}\,\makebox[24.5pt][r]{{\fontsize{6.1}{7}\selectfont\textcolor{resultgain}{(+453.24)}}} & \textbf{1520.65}\,\makebox[24.5pt][r]{{\fontsize{6.1}{7}\selectfont\textcolor{resultgain}{(+310.99)}}} & \textbf{623.21}\,\makebox[24.5pt][r]{{\fontsize{6.1}{7}\selectfont\textcolor{resultgain}{(+142.25)}}} & \textbf{91.85}\,\makebox[19pt][r]{{\fontsize{6.1}{7}\selectfont\textcolor{resultgain}{(+4.55)}}}\\
\addlinespace[.5pt]
LLaVA-OV-1.5-8B & 84.33\,\makebox[22pt][r]{} & 83.79\,\makebox[19pt][r]{} & 26.20\,\makebox[17.1pt][r]{} & 5.99\,\makebox[17.1pt][r]{} & 1768.14\,\makebox[24.5pt][r]{} & 1277.30\,\makebox[24.5pt][r]{} & 490.84\,\makebox[24.5pt][r]{} & 89.00\,\makebox[19pt][r]{}\\
\rowcolor{oursrow}\hspace{.5em}\textbf{+ SPEAR} & \textbf{88.43}\,\makebox[22pt][r]{{\fontsize{6.1}{7}\selectfont\textcolor{resultgain}{(+4.10)}}} & \textbf{87.93}\,\makebox[19pt][r]{{\fontsize{6.1}{7}\selectfont\textcolor{resultgain}{(+4.14)}}} & \textbf{21.80}\,\makebox[17.1pt][r]{{\fontsize{6.1}{7}\selectfont\textcolor{resultgain}{(-4.40)}}} & \textbf{4.42}\,\makebox[17.1pt][r]{{\fontsize{6.1}{7}\selectfont\textcolor{resultgain}{(-1.57)}}} & \textbf{2242.81}\,\makebox[24.5pt][r]{{\fontsize{6.1}{7}\selectfont\textcolor{resultgain}{(+474.67)}}} & \textbf{1628.17}\,\makebox[24.5pt][r]{{\fontsize{6.1}{7}\selectfont\textcolor{resultgain}{(+350.87)}}} & \textbf{614.64}\,\makebox[24.5pt][r]{{\fontsize{6.1}{7}\selectfont\textcolor{resultgain}{(+123.80)}}} & \textbf{93.05}\,\makebox[19pt][r]{{\fontsize{6.1}{7}\selectfont\textcolor{resultgain}{(+4.05)}}}\\
\midrule
Qwen3.5-2B & 83.60\,\makebox[22pt][r]{} & 82.78\,\makebox[19pt][r]{} & 42.40\,\makebox[17.1pt][r]{} & 9.91\,\makebox[17.1pt][r]{} & 1640.72\,\makebox[24.5pt][r]{} & 1214.45\,\makebox[24.5pt][r]{} & 426.27\,\makebox[24.5pt][r]{} & 86.30\,\makebox[19pt][r]{}\\
\rowcolor{oursrow}\hspace{.5em}\textbf{+ SPEAR} & \textbf{87.90}\,\makebox[22pt][r]{{\fontsize{6.1}{7}\selectfont\textcolor{resultgain}{(+4.30)}}} & \textbf{87.02}\,\makebox[19pt][r]{{\fontsize{6.1}{7}\selectfont\textcolor{resultgain}{(+4.24)}}} & \textbf{33.60}\,\makebox[17.1pt][r]{{\fontsize{6.1}{7}\selectfont\textcolor{resultgain}{(-8.80)}}} & \textbf{6.44}\,\makebox[17.1pt][r]{{\fontsize{6.1}{7}\selectfont\textcolor{resultgain}{(-3.47)}}} & \textbf{2175.78}\,\makebox[24.5pt][r]{{\fontsize{6.1}{7}\selectfont\textcolor{resultgain}{(+535.06)}}} & \textbf{1612.92}\,\makebox[24.5pt][r]{{\fontsize{6.1}{7}\selectfont\textcolor{resultgain}{(+398.47)}}} & \textbf{562.86}\,\makebox[24.5pt][r]{{\fontsize{6.1}{7}\selectfont\textcolor{resultgain}{(+136.59)}}} & \textbf{90.80}\,\makebox[19pt][r]{{\fontsize{6.1}{7}\selectfont\textcolor{resultgain}{(+4.50)}}}\\
\bottomrule\end{tabular}\end{table}

%% file: tables/main_capabilities.tex
\begin{table}[!t]
\caption{\textbf{Comparison on MME, ARO, and AMBER.}
Best: \textbf{bold}; second-best: \underline{underlined}.}
\label{tab:capability-results}
\centering\fontsize{7.1}{8}\selectfont\setlength{\tabcolsep}{.5pt}
\renewcommand{\arraystretch}{1.17}
\begin{tabularx}{\linewidth}{@{}p{1.48in}
 *{2}{>{\hsize=1.2\hsize\linewidth=\hsize\centering\arraybackslash}X}
 >{\hsize=1.05\hsize\linewidth=\hsize\centering\arraybackslash}X
 *{5}{>{\hsize=.91925\hsize\linewidth=\hsize\centering\arraybackslash}X}
 >{\hsize=1.16\hsize\linewidth=\hsize\centering\arraybackslash}X
 *{3}{>{\hsize=.93125\hsize\linewidth=\hsize\centering\arraybackslash}X}@{}}
\toprule
 & \multicolumn{3}{c}{\textbf{MME}} & \multicolumn{4}{c}{\textbf{ARO}} & \multicolumn{5}{c}{\textbf{AMBER}}\\
\cmidrule(lr){2-4}\cmidrule(lr){5-8}\cmidrule(lr){9-13}
 & & & & \multicolumn{2}{c}{Visual Genome} & COCO & Flickr & Overall & \multicolumn{2}{c}{Generative} & \multicolumn{2}{c}{Discriminative}\\
\cmidrule(lr){5-6}\cmidrule(lr){7-7}\cmidrule(lr){8-8}\cmidrule(lr){9-9}\cmidrule(lr){10-11}\cmidrule(lr){12-13}
Method & Total$\uparrow$ & Percep.$\uparrow$ & Cogn.$\uparrow$ & Rel.$\uparrow$ & Attr.$\uparrow$ & Order$\uparrow$ & Order$\uparrow$
 & Score$\uparrow$ & CHAIR$\downarrow$ & Cover$\uparrow$ & Acc.$\uparrow$ & F1$\uparrow$\\
\midrule
\rowcolor{greedyrow}Greedy & 1825.18 & 1355.81 & 469.37 & 71.44 & 79.15 & 85.96 & 87.22 & 86.00 & 12.70 & \underline{77.70} & 81.70 & 84.80\\
Beam search & 1807.28 & 1342.70 & 464.58 & 73.54 & 80.58 & 86.00 & 87.25 & 86.20 & 12.30 & \textbf{78.70} & 81.60 & 84.70\\
Nucleus sampling & 1834.96 & 1362.53 & 472.43 & 72.86 & 78.79 & 85.90 & 87.18 & 85.90 & 12.30 & 76.40 & 81.10 & 84.30\\
\midrule[.8pt]
VCD {\fontsize{6.7}{7.3}\selectfont\citet{leng2024vcd}} & 1981.03 & 1455.31 & \underline{525.72} & 80.11 & 80.14 & 69.24 & 75.52 & 90.15 & 8.70 & 73.20 & 85.50 & 89.00\\
OPERA {\fontsize{6.7}{7.3}\selectfont\citet{huang2024opera}} & \underline{1992.57} & 1473.99 & 518.58 & \underline{86.72} & 93.86 & \textbf{98.55} & \textbf{98.10} & \underline{91.65} & 6.80 & 72.80 & \textbf{87.00} & \textbf{90.10}\\
HALC {\fontsize{6.7}{7.3}\selectfont\citet{chen2024halc}} & 1991.46 & \underline{1474.74} & 516.72 & 79.44 & 85.62 & 65.04 & 68.08 & 91.00 & 7.70 & 73.10 & \underline{86.70} & 89.70\\
IMCCD {\fontsize{6.7}{7.3}\selectfont\citet{li2025imccd_v2}} & 1958.03 & 1442.46 & 515.57 & 81.93 & 78.48 & 79.23 & 83.86 & 90.45 & 8.20 & 73.50 & 86.30 & 89.10\\
DeCo {\fontsize{6.7}{7.3}\selectfont\citet{wang2025deco}} & 1976.29 & 1467.36 & 508.93 & 77.44 & 81.91 & 63.55 & 69.72 & \underline{91.65} & \underline{6.50} & 74.10 & \underline{86.70} & \underline{89.80}\\
LVLMs-Saliency {\fontsize{6.7}{7.3}\selectfont\citet{zhang2026saliency}} & 1955.60 & 1420.95 & \textbf{534.65} & 68.56 & 92.01 & 96.92 & \underline{98.06} & 90.25 & 8.80 & 70.30 & 86.00 & 89.30\\
HulluEdit {\fontsize{6.7}{7.3}\selectfont\citet{lin2026hulluedit}} & 1976.99 & 1471.64 & 505.35 & 73.56 & \underline{94.10} & \underline{97.15} & 97.50 & \underline{91.65} & 6.80 & 73.60 & \textbf{87.00} & \textbf{90.10}\\
\midrule[.8pt]
\rowcolor{oursrow}\textbf{SPEAR (Ours)} & \textbf{2034.51} & \textbf{1526.30} & 508.21 & \textbf{88.96} & \textbf{94.13} & 96.20 & 97.06 & \textbf{92.25} & \textbf{5.60} & 73.60 & \textbf{87.00} & \textbf{90.10}\\
\bottomrule\end{tabularx}\end{table}

%% file: tables/ablation_pair.tex
\begin{table}[!t]
 \begin{minipage}[t]{2.65in}
  \input{tables/ablations}
 \end{minipage}\hfill
 \begin{minipage}[t]{2.65in}
  \input{tables/hyperparameters}
 \end{minipage}
\end{table}

%% file: tables/ablations.tex
\setlength{\abovecaptionskip}{0pt}\setlength{\belowcaptionskip}{10pt}
\caption{\textbf{Component ablations.} POPE-COCO adversarial F1 and CHAIR sentence/instance rates (\%). OV: OneVision. SPEAR is shaded and bold; $^\dagger$ matches its selected-token count.}
\label{tab:ablation-results}
\centering\fontsize{7}{8.1}\selectfont\setlength{\tabcolsep}{1.2pt}
\renewcommand{\arraystretch}{1.31}
\begin{tabularx}{\linewidth}{@{}lYYY@{\hspace{4pt}}YYY@{}}
\toprule
 & \multicolumn{3}{c}{\fontsize{6.4}{7}\selectfont Qwen3-VL-2B} & \multicolumn{3}{c}{\fontsize{6.4}{7}\selectfont LLaVA-OV-1.5-4B}\\
\cmidrule(lr){2-4}\cmidrule(lr){5-7}
 & \multicolumn{2}{c}{CHAIR} & POPE & \multicolumn{2}{c}{CHAIR} & POPE\\
\cmidrule(lr){2-3}\cmidrule(lr){4-4}\cmidrule(lr){5-6}\cmidrule(lr){7-7}
Variant & $C_S\downarrow$ & $C_I\downarrow$ & F1$\uparrow$ & $C_S\downarrow$ & $C_I\downarrow$ & F1$\uparrow$\\
\midrule
{\fontsize{6.3}{7.4}\selectfont Greedy} & 39.80 & 12.18 & 79.52 & 32.00 & 7.77 & 83.00\\
{\fontsize{6.3}{7.4}\selectfont Equal-rate$^\dagger$} & 32.60 & 7.57 & 85.73 & 27.80 & 5.63 & 87.41\\
{\fontsize{6.3}{7.4}\selectfont w/o suppression} & 35.60 & 8.54 & 82.93 & 29.80 & 8.63 & 85.63\\
{\fontsize{6.3}{7.4}\selectfont Positive only} & 34.20 & 7.16 & 84.49 & 28.40 & 6.65 & 86.41\\
\rowcolor{ablationrow} {\fontsize{6.3}{7.4}\selectfont \textbf{SPEAR (Ours)}} & \textbf{30.80} & \textbf{5.52} & \textbf{86.92} & \textbf{26.20} & \textbf{5.06} & \textbf{87.42}\\
\bottomrule
\end{tabularx}

%% file: tables/hyperparameters.tex
\setlength{\abovecaptionskip}{0pt}\setlength{\belowcaptionskip}{10pt}
\caption{\textbf{Hyperparameter sensitivity.} CHAIR-500 rates (\%). Left: support/suppression retention $f/2f$; right: KL budget $\kappa$. Each scan varies one parameter; minima are shaded and bold.}
\label{tab:hyperparameters}
\centering\fontsize{6.7}{8.2}\selectfont\setlength{\tabcolsep}{.8pt}
\renewcommand{\arraystretch}{1.06}
\begin{tabularx}{\linewidth}{@{}YYYY@{\hspace{4pt}}YYY@{}}
\toprule
\multicolumn{7}{c}{Qwen3-VL-2B}\\
\cmidrule(lr){1-7}
\multicolumn{4}{c}{Retention scan} & \multicolumn{3}{c}{KL-budget scan}\\
\cmidrule(lr){1-4}\cmidrule(lr){5-7}
\shortstack{Support\\$f$} & \shortstack{Suppress.\\$2f$} & $C_S\downarrow$ & $C_I\downarrow$ & $\kappa$ & $C_S\downarrow$ & $C_I\downarrow$\\
\midrule
\cellcolor{ablationrow}\textbf{0.05} & \cellcolor{ablationrow}\textbf{0.10} & \cellcolor{ablationrow}\textbf{30.80} & \cellcolor{ablationrow}\textbf{5.52} & 0.0005 & 34.20 & 7.77\\
0.10 & 0.20 & 33.20 & 6.10 & 0.0010 & 32.60 & 6.33\\
0.15 & 0.30 & 31.40 & 5.70 & \cellcolor{ablationrow}\textbf{0.0025} & \cellcolor{ablationrow}\textbf{30.80} & \cellcolor{ablationrow}\textbf{5.52}\\
0.20 & 0.40 & 34.20 & 7.02 & 0.0050 & 31.40 & 5.92\\
0.30 & 0.60 & 33.60 & 6.38 & 0.0100 & 35.20 & 7.70\\
0.40 & 0.80 & 35.20 & 8.79 & 0.0200 & 35.60 & 8.63\\
0.50 & 1.00 & 34.60 & 7.81 & 0.0500 & 33.80 & 6.97\\
\bottomrule
\end{tabularx}

%% file: tables/suppression_controls.tex
\begin{table}[!t]
 \begin{minipage}[t]{2.65in}
  \setlength{\abovecaptionskip}{0pt}\setlength{\belowcaptionskip}{5pt}
  \caption{\RaggedRight\textbf{Matched selection controls.} POPE-COCO adversarial F1; CHAIR sentence/instance rates $C_S/C_I$ (\%). Equal-rate/SPEAR reuse Table \ref{tab:ablation-results}.\strut}
  \label{tab:suppression-controls}
  \centering\fontsize{7.5}{8.8}\selectfont
  \setlength{\tabcolsep}{3pt}\renewcommand{\arraystretch}{1.05}
  \begin{tabularx}{\linewidth}{@{}Xrrr@{}}
   \toprule
   Method & F1$\uparrow$ & $C_S\downarrow$ & $C_I\downarrow$\\
   \midrule
   \multicolumn{4}{l}{\textbf{Qwen3-VL-2B}}\\
   \textcolor[HTML]{3066B7}{Equal-rate} & 85.73 & 32.60 & 7.57\\
   \textcolor[HTML]{8746A2}{Direct-support replacement} & 82.90 & 34.80 & 8.52\\
   \rowcolor{ablationrow}\textbf{Full SPEAR} & \textbf{86.92} & \textbf{30.80} & \textbf{5.52}\\
   \midrule
   \multicolumn{4}{l}{\textbf{LLaVA-OneVision-1.5-4B}}\\
   \textcolor[HTML]{3066B7}{Equal-rate} & 87.41 & 27.80 & 5.63\\
   \textcolor[HTML]{8746A2}{Direct-support replacement} & 85.60 & 29.80 & 8.65\\
   \rowcolor{ablationrow}\textbf{Full SPEAR} & \textbf{87.42} & \textbf{26.20} & \textbf{5.06}\\
   \bottomrule
  \end{tabularx}
 \end{minipage}\hfill
 \begin{minipage}[t]{2.65in}
  \setlength{\abovecaptionskip}{0pt}\setlength{\belowcaptionskip}{5pt}
  \caption{\RaggedRight\textbf{Quota reallocation.} Qwen3-VL-2B CHAIR sentence/instance rates $C_S/C_I$ and object recall (\%). Quota: requested share moved to suppression; shading: default.\strut}
  \label{tab:suppression-reallocation}
  \centering\fontsize{7.5}{8.8}\selectfont
  \setlength{\tabcolsep}{2.3pt}\renewcommand{\arraystretch}{1.05}
  \begin{tabularx}{\linewidth}{@{}Xrrr@{}}
   \toprule
   Quota & $C_S\downarrow$ & $C_I\downarrow$ & Recall$\uparrow$\\
   \midrule
   \rowcolor{ablationrow}\textbf{Default} & \textbf{30.80} & \textbf{5.52} & \textbf{75.88}\\
   10\% & 31.20 & 5.72 & 72.50\\
   30\% & 33.40 & 6.34 & 72.81\\
   50\% & 37.20 & 10.56 & 72.50\\
   \bottomrule
  \end{tabularx}
 \end{minipage}
\end{table}

%% file: sections/layer_efficiency_results.tex
\subsection{Region Localization and Inference Cost}
\label{sec:sensitivity-cost}\label{sec:localization-cost}

\begin{figure}[!htb]
 \setlength{\abovecaptionskip}{7pt}
 \centering\includegraphics[width=\linewidth]{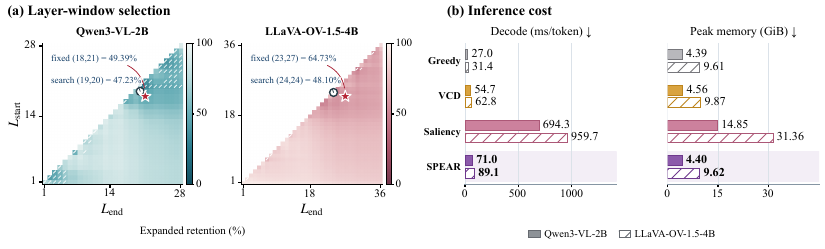}
 \caption{\textbf{Layer-window selection and inference cost.}
 (a) Development-set retention (\%) by one-based layer windows.
 Slashes: below 95\% reference coverage in either correctness group;
 stars/circles: fixed/search windows. (b) Mean decode time and peak
 allocated memory for 256-token outputs. Saliency: full LVLMs-Saliency;
 solid/hatched bars: Qwen/LLaVA; shading: SPEAR.
 Full metrics: Table \ref{tab:efficiency}.}
 \label{fig:layer-efficiency}
\end{figure}

Figure \ref{fig:layer-efficiency}(a) minimizes token retention over contiguous
windows with at least 95\% reference coverage in each correctness group.
The narrow search windows and fixed study windows both meet this criterion.
SPEAR costs 2.63/2.84 times greedy on Qwen/LLaVA, about one tenth of full
LVLMs-Saliency, with memory close to greedy. Similar proposal-variant costs
point to shared forward/gradient computation as the main cost; neighbor
expansion retains context at little extra cost. Appendix
\ref{app:ablation-details} gives window choices and complete measurements.

%% file: sections/related_work.tex
\section{Related Work}
\label{sec:related-work}

Preference learning aligns responses with factual visual feedback
\citep{sun2023aligninglargemultimodalmodels}.
Inference-time methods modify decoding through contrastive predictions under
different visual conditions \citep{leng2024vcd,chen2024halc} or penalties on
concentrated attention \citep{huang2024opera}.
Subspace editing separates visual evidence from conflicting priors in hidden
states and selectively suppresses the latter
\citep{lin2026hulluedit}.
SPEAR instead calibrates candidate probabilities using signed token responses
that distinguish direct support from stronger suppression of the competing token.

Attention-guided visual interventions use internal model signals to enhance
small visual details \citep{zhang2025knowwhere,tian2025recurrent}.
Adaptive reinforcement selects aligned visual patches \citep{zhu2026air},
while layer-wise interventions adjust image and text attention
\citep{ren2026age}.
Saliency combines attention and gradients to measure token influence and
guide selection or context refocusing \citep{zhang2026saliency}.
SPEAR examines candidate competition within attended regions, prioritizing
suppressive evidence while retaining support for both candidates.

%% file: sections/conclusion.tex
\section{Conclusion}
\label{sec:conclusion}

In this paper, we propose SPEAR for training-free hallucination mitigation.
SPEAR localizes visual evidence and aggregates signed responses, prioritizing
competitor suppression alongside direct support.
KL-bounded calibration adjusts candidate probabilities while preserving
candidate mass. Experiments demonstrate SPEAR's effectiveness in mitigating
hallucinations.

%% file: sections/statements.tex
\newif\ifshowaistatement
\showaistatementfalse 
\ifshowaistatement
\section*{AI Use Statement}
Artificial intelligence (AI) assistance contributes to manuscript drafting,
LaTeX editing, mathematical derivation review, and figure composition from
existing experimental records. It also supports bibliographic and formatting
checks. Mechanistic measurements come from archived observations, and
benchmark results come from the supplied experimental records. The authors
are responsible for verifying the scientific claims and submission materials.

\fi

%% file: appendices/additional_results.tex
\section{Additional Mechanistic Results}
\label{app:additional-mechanisms}

\subsection{Attention Localization and Proposal Coverage}

\begin{figure}[!ht]
 \centering\includegraphics[width=5.50in]{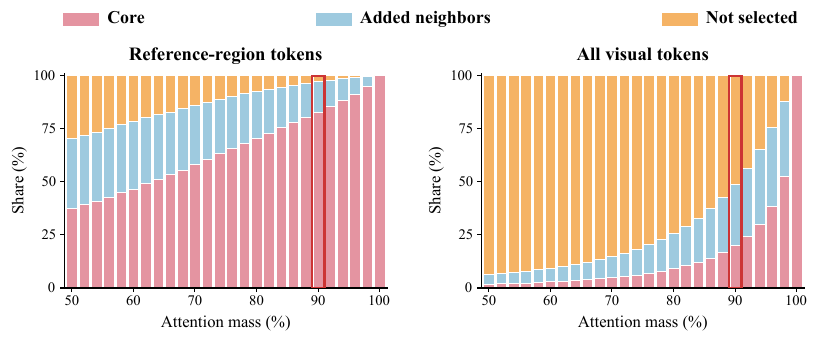}
 \caption{\textbf{Attention narrows response computation.} Coverage/retention
 for 908 Qwen3-VL-2B events. Stacks: core, added neighbors, unselected
 tokens; 2\% attention-mass steps; red: 90\%.}
 \label{fig:proposal}
\end{figure}

Figure \ref{fig:attention}(a) shows regional attention throughout the
decoder. Ratios exceed one across broad depth ranges in both correctness
groups; architecture-specific profiles motivate different layer windows. Among incorrect events, regional attention
exceeds matched background attention in 97.73\%, 97.66\%, and 98.80\%
of cases for Qwen, Ministral, and LLaVA, with geometric mean ratios
of 8.31, 5.15, and 11.95, respectively.

\begin{figure}[p]
 \centering\includegraphics[width=5.50in]{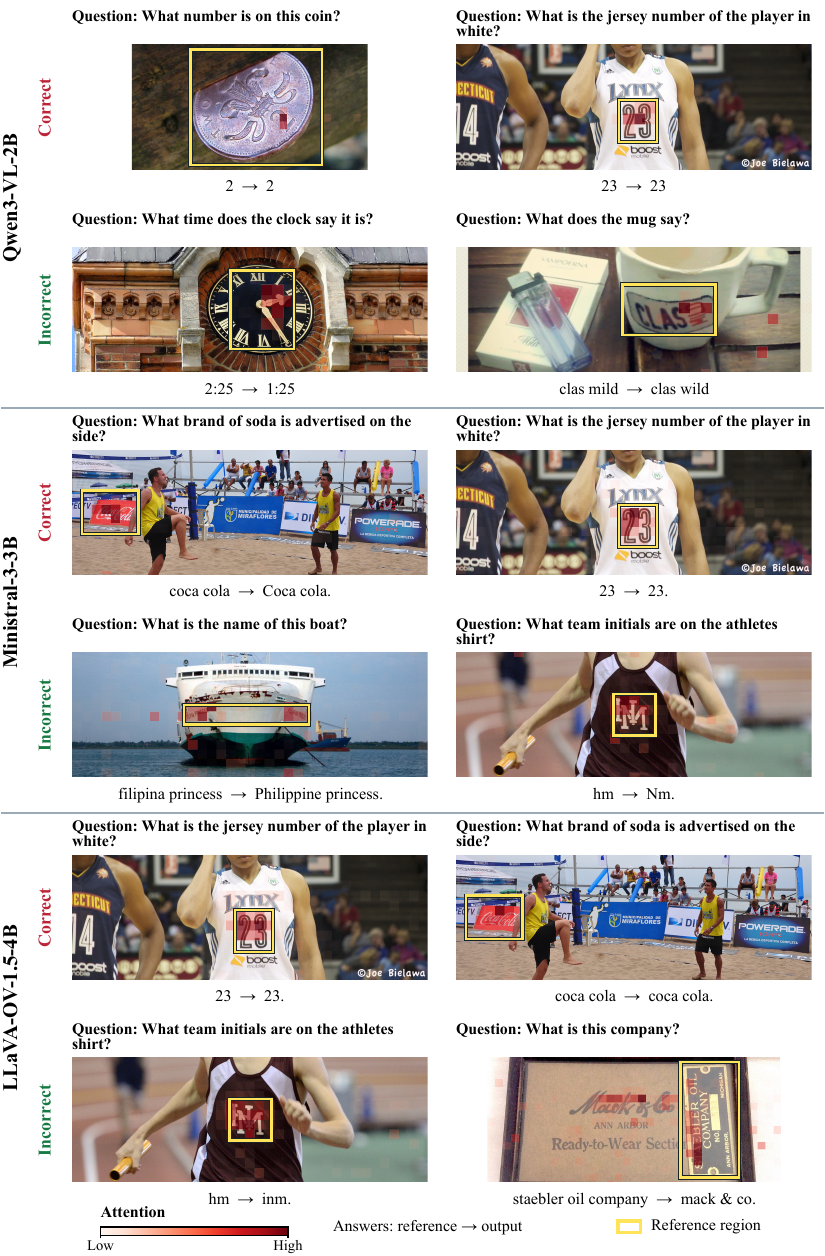}
 \caption{\textbf{Localized attention in correct and incorrect answers.}
 Two correct cases precede two incorrect cases per model.
 Red shows image-wise normalized attention within proposals; gold boxes locate
 complete reference regions. Answers: reference $\to$ output; OV: OneVision.}
 \label{fig:attention-examples}\label{fig:crossmodel-proposals}
\end{figure}

Figure \ref{fig:attention-examples} presents two correct and two incorrect
answers per model. The Qwen clock example from Figure \ref{fig:attention}(b)
predicts \textit{``1:25''} for a clock annotated as \textit{``2:25''},
while the coin example correctly reads \textit{``2''}. Both place their
maximum attention inside the reference region. The gallery shows attention and expanded proposals covering relevant
content in both groups.

At 90\% attention mass, the full 908-event core recalls 82.98\% of
reference tokens and retains 20.04\% of visual tokens. Expansion recalls
97.29\% with a 95\% event-bootstrap interval of [96.81, 97.74]\%,
and retains 49.00\% with interval [47.97, 50.05]\%.
The expanded correct/incorrect recall is 97.36\%/96.60\%, and retention
is 48.91\%/49.85\%. Full reference coverage occurs in 76.76\% of events.
The proposal retains reference-region tokens and neighboring visual context.
Figure \ref{fig:proposal} compares reference-token coverage and full-image
retention across thresholds of 50\%--100\%.

\begin{figure}[!ht]
 \centering\includegraphics[width=4.80in]{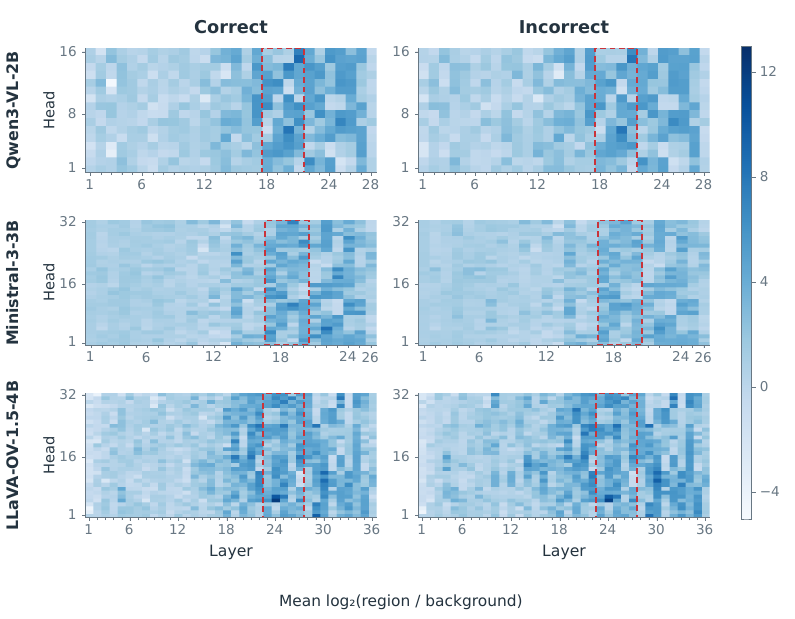}
 \caption{Head-level regional attention in correct (left) and incorrect
 (right) events. Rows show Qwen3-VL-2B, Ministral-3-3B, and LLaVA-OneVision
 (OV)-1.5-4B. The shared vertical scale gives mean $\log_2$ regional/background
 density ratios; all observed values lie within its range. Red dashed frames
 mark layers 18 to 21, 17 to 20, and 23 to 27, respectively.}
 \label{fig:all-head-maps}
\end{figure}

\begin{figure}[!ht]
 \centering\includegraphics[width=5.50in]{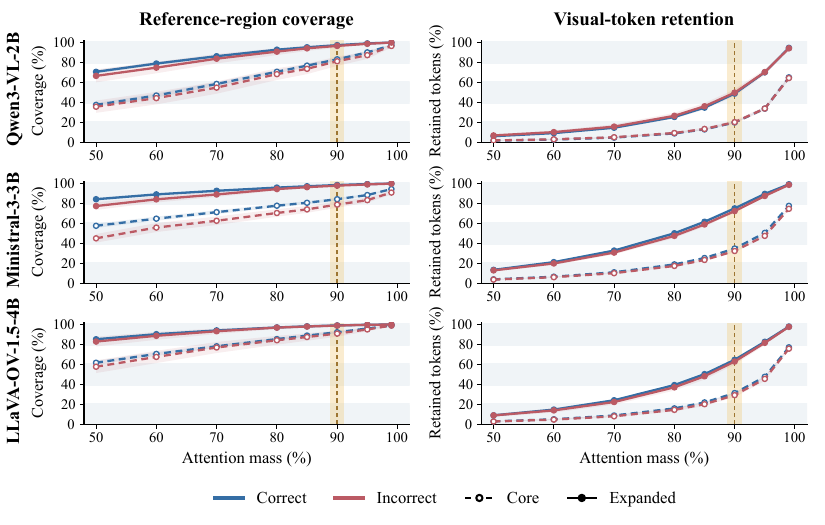}
 \caption{Full-cohort coverage and retention by correctness group.
 Rows show Qwen3-VL-2B, Ministral-3-3B, and LLaVA-OneVision (OV)-1.5-4B.
 Blue/rose curves show correct/incorrect events; dashed/solid curves show
 core/expanded proposals. Bands give event means plus or minus 1.96
 standard errors. The shaded vertical band marks 90\% attention mass.}
 \label{fig:all-coverage-curves}
\end{figure}

Figures \ref{fig:all-head-maps} and \ref{fig:all-coverage-curves} provide
paired head maps and full-cohort coverage curves for the three models.
The descriptive windows average all query heads over layers 18 to 21
for Qwen, 17 to 20 for Ministral, and 23 to 27 for LLaVA, matching the
middle-to-late ranges in Figure \ref{fig:attention}(a). Head maps report
mean $\log_2$ regional/background attention-density ratios.

At 90\% mass, expanded correct/incorrect recall is
98.47\%/97.87\% in Ministral and 99.08\%/98.94\% in LLaVA. The retained
visual-token fractions are 75.14\%/72.40\% and 64.68\%/62.97\%, respectively.
Both models achieve high reference coverage with larger proposals than Qwen.

\FloatBarrier
\subsection{Candidate Budget and Reference-token Coverage}
\label{app:topk-coverage}

\begin{figure}[!ht]
 \centering\includegraphics[width=5.30in]{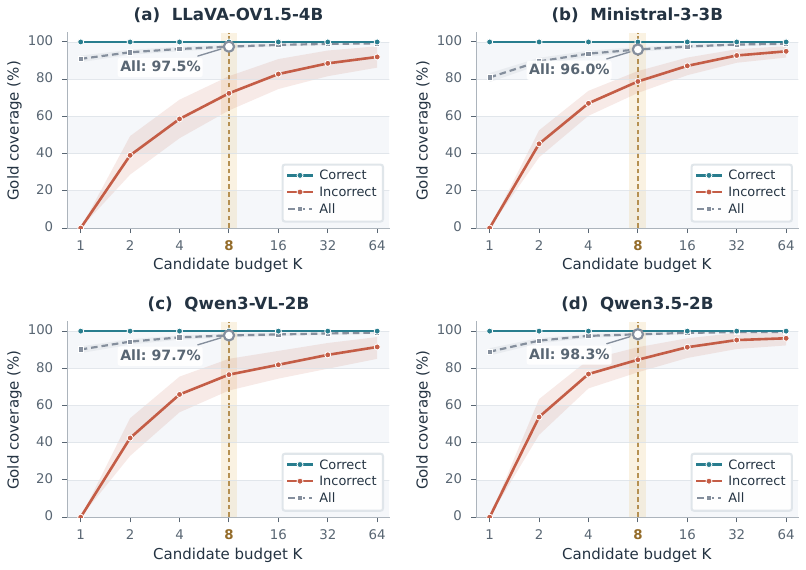}
 \caption{\textbf{Reference-token coverage versus candidate budget.}
 Coverage tests whether any compatible reference continuation belongs to
 the natural top-$K$ set, for $K\in\{1,2,4,8,16,32,64\}$.
 Curves separate correct, incorrect, and all valid events; shaded bands
 give 95\% image-bootstrap intervals. The highlighted $K=8$ annotations
 report all-event coverage. OV denotes OneVision.}
 \label{fig:topk-coverage}
\end{figure}

Figure \ref{fig:topk-coverage} measures whether the natural top-$K$ set
contains at least one token compatible with the reference continuation.
We evaluate Qwen3-VL-2B, Ministral-3-3B, LLaVA-OneVision-1.5-4B, and
Qwen3.5-2B on TextVQA. Means and 95\% image-bootstrap intervals summarize
coverage across valid image-question pairs evaluated by each model.

At $K=8$, reference-token coverage reaches 96.0\%--98.3\% across the
four models. Larger candidate sets increase coverage and require more
candidate-gradient evaluations. The top-$8$ budget retains broad
reference-token coverage with eight candidate responses per step.

\FloatBarrier
\subsection{Regional Emphasis Across Targets and Strengths}
\label{app:regional-intervention}

We test whether emphasizing useful content within the correct region
improves discrimination. At a fixed layer, let
$\mu_{\mathcal R,h}^{(\ell)}=\sum_{j\in\mathcal R}A_{h,j}^{(\ell)}$
be the regional attention mass and
$w_{h,j}^{(\ell)}=A_{h,j}^{(\ell)}/\mu_{\mathcal R,h}^{(\ell)}$
its conditional distribution. We redistribute attention toward a target
$u_{h,j}^{(\ell)}$ with strength $\epsilon$:
\begin{equation}
 A_{h,j}^{\prime(\ell)}=A_{h,j}^{(\ell)}+
 \epsilon\mu_{\mathcal R,h}^{(\ell)}
       (u_{h,j}^{(\ell)}-w_{h,j}^{(\ell)}),\qquad j\in\mathcal R
 \label{eq:regional-redistribution}
\end{equation}
Regional mass and attention outside $\mathcal R$ remain fixed.
The net margin response, $J_{\rm net}=J_{\rm target}-J_{\rm base}$,
subtracts the original mixture response from the target response, both
weighted by each head's regional mass (Proposition \ref{prop:regional-response}).

\begin{figure}[!t]
 \centering\includegraphics[width=5.30in]{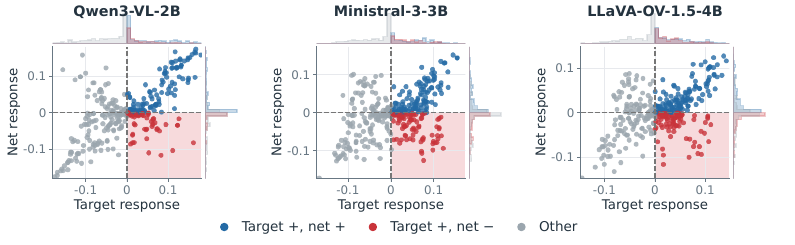}
 \caption{\textbf{Visual emphasis across three models.}
 Panels show Qwen3-VL-2B, Ministral-3-3B, and LLaVA-OneVision-1.5-4B.
 Each panel shows target versus net margin response for 480 directions,
 with inverse hyperbolic sine displays and raw-value ticks.
 Red points identify positive target responses with negative net responses.}
 \label{fig:replacement-cost}\label{fig:emphasis-other-models}
\end{figure}
Figure \ref{fig:replacement-cost} compares all three backbones using the
same target rules and depths.

\begin{figure}[!ht]
 \centering\includegraphics[width=5.30in]{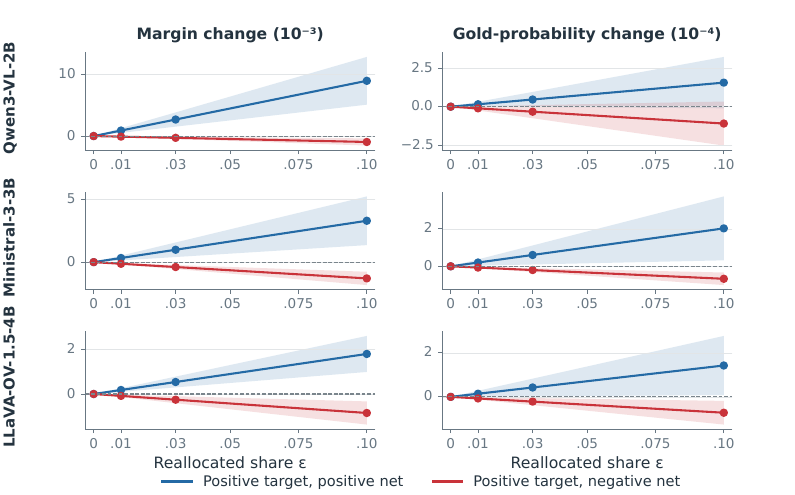}
 \caption{Measured finite effects of regional emphasis. Rows show Qwen3-VL-2B,
 Ministral-3-3B, and LLaVA-OneVision (OV)-1.5-4B. Columns report changes
 in the reference/competitor margin and full-vocabulary reference-token
 probability. Baseline derivatives fix the two positive-target groups.
 Curves average directions within events, then events, with 95\% intervals;
 zero strength is the identity.}
 \label{fig:finite-emphasis}
\end{figure}

Figure \ref{fig:replacement-cost} applies
$\operatorname{asinh}(x/0.005)$ to both scatter coordinates and retains
raw-value ticks. Figure \ref{fig:finite-emphasis} measures full-vocabulary softmax probability
for the reference token. Directions are averaged within each event before
computing group means and normal 95\% intervals.

Table \ref{tab:emphasis-prevalence} reports negative-net prevalence
among positive-target directions. The effect occurs under high-attention,
random, and uniform targets in both correctness groups.

\begin{table}[!ht]
 \centering\small\setlength{\tabcolsep}{4pt}
 \caption{Negative-net directions among positive-target directions, as numerator/denominator. The target rules use the top 20\% of regional attention, an equally sized random subset, or the full uniform region. OV denotes OneVision.}
 \label{tab:emphasis-prevalence}
 \begin{tabularx}{\linewidth}{Xlrrr}
 \toprule
 Model & Group & High attention & Random & Uniform\\
 \midrule
 Qwen3-VL-2B & Correct & 15/45 & 13/46 & 20/38\\
 Qwen3-VL-2B & Incorrect & 15/42 & 13/43 & 13/43\\
 Ministral-3-3B & Correct & 14/41 & 20/43 & 28/41\\
 Ministral-3-3B & Incorrect & 15/44 & 17/41 & 16/37\\
 LLaVA-OV-1.5-4B & Correct & 15/52 & 17/51 & 29/48\\
 LLaVA-OV-1.5-4B & Incorrect & 17/40 & 21/45 & 22/46\\
 \bottomrule
 \end{tabularx}
\end{table}

Table \ref{tab:finite-full} reports actual changes at all three strengths.
Subgroups use the original derivative signs, and each event has equal
weight after averaging its directions. Negative mean margin changes support
the emphasis interpretation in Section \ref{sec:replacement-cost}.

\begin{table}[!ht]
 \centering\small\setlength{\tabcolsep}{4pt}
 \caption{Actual finite margin change for positive-target, negative-net directions at all strengths. Values and 95\% event-bootstrap intervals are in units of $10^{-3}$. Counts distinguish contributing events from directions; OV denotes OneVision.}
 \label{tab:finite-full}
 \begin{tabularx}{\linewidth}{Xlrrrrl}
 \toprule
 Model & Group & $\epsilon$ & Events & Dirs. & Mean $\Delta$ & 95\% interval\\
 \midrule
 Qwen3-VL-2B & Correct & 0.01 & 16 & 48 & -0.075 & [-0.173, -0.016]\\
  &  & 0.03 & 16 & 48 & -0.229 & [-0.522, -0.054]\\
  &  & 0.10 & 16 & 48 & -0.771 & [-1.755, -0.184]\\
 Qwen3-VL-2B & Incorrect & 0.01 & 14 & 41 & -0.117 & [-0.195, -0.048]\\
  &  & 0.03 & 14 & 41 & -0.354 & [-0.586, -0.149]\\
  &  & 0.10 & 14 & 41 & -1.165 & [-1.941, -0.487]\\
 Ministral-3-3B & Correct & 0.01 & 19 & 62 & -0.134 & [-0.237, -0.066]\\
  &  & 0.03 & 19 & 62 & -0.402 & [-0.712, -0.195]\\
  &  & 0.10 & 19 & 62 & -1.340 & [-2.375, -0.646]\\
 Ministral-3-3B & Incorrect & 0.01 & 18 & 48 & -0.125 & [-0.182, -0.069]\\
  &  & 0.03 & 18 & 48 & -0.376 & [-0.548, -0.211]\\
  &  & 0.10 & 18 & 48 & -1.255 & [-1.830, -0.703]\\
 LLaVA-OV-1.5-4B & Correct & 0.01 & 19 & 61 & -0.074 & [-0.122, -0.038]\\
  &  & 0.03 & 19 & 61 & -0.224 & [-0.366, -0.115]\\
  &  & 0.10 & 19 & 61 & -0.745 & [-1.219, -0.385]\\
 LLaVA-OV-1.5-4B & Incorrect & 0.01 & 15 & 60 & -0.099 & [-0.218, -0.026]\\
  &  & 0.03 & 15 & 60 & -0.297 & [-0.657, -0.080]\\
  &  & 0.10 & 15 & 60 & -0.993 & [-2.191, -0.271]\\
 \bottomrule
 \end{tabularx}
\end{table}

\subsection{Candidate Roles, Coexistence, and Sensitivity}

Table \ref{tab:roles-full} gives the complete four-role proportions for
Figure \ref{fig:candidate-roles}. Direct support remains frequent in both
groups, whereas inhibitory support tokens (role II) occupy a smaller token
fraction in incorrect events across all three models. The coexistence
rates establish competing effects within individual events.

\begin{table}[!ht]
 \centering\small\setlength{\tabcolsep}{4pt}
 \caption{Four diagnostic roles within the reference region (percent) and mean role-II token count. Each event has equal weight. Coexistence requires favorable and unfavorable tokens each to occupy at least 5\% of the region. OV denotes OneVision.}
 \label{tab:roles-full}
 \begin{tabularx}{\linewidth}{Xlrrrrrr}
 \toprule
 Model & Group & I & II & III & IV & Coexist. & Mean II\\
 \midrule
 Qwen3-VL-2B & Correct & 57.14 & 13.19 & 6.23 & 23.45 & 69.15 & 4.30\\
 Qwen3-VL-2B & Incorrect & 59.60 & 0.62 & 1.91 & 37.87 & 69.32 & 0.40\\
 Ministral-3-3B & Correct & 43.75 & 13.76 & 8.04 & 34.45 & 78.97 & 5.17\\
 Ministral-3-3B & Incorrect & 47.63 & 4.17 & 4.57 & 43.62 & 80.12 & 1.33\\
 LLaVA-OV-1.5-4B & Correct & 41.27 & 13.69 & 9.69 & 35.35 & 74.67 & 5.75\\
 LLaVA-OV-1.5-4B & Incorrect & 56.37 & 3.95 & 2.69 & 36.99 & 74.70 & 1.70\\
 \bottomrule
 \end{tabularx}
\end{table}

For each event, raw head responses are summed and then averaged over all
layers before assigning roles with threshold $10^{-7}$. The display divides
both coordinates by
$\max\{\sqrt{\operatorname{mean}_{j\in\mathcal R}[\Gamma_j(g)^2+
\Delta\Gamma_j(g,r)^2]},10^{-12}\}$ and applies
$\operatorname{asinh}(x/0.2)$. The scatter retains one point per regional
token; each event contributes unit total weight to each marginal histogram.
Tokens with $|\Delta\Gamma|\leq10^{-7}$ form a neutral category.

Table \ref{tab:role-robustness} excludes candidate pairs that differ only
in whitespace or letter case and also reports a larger-threshold check.
Within-region coexistence remains high after alias exclusion, and
the larger threshold preserves the combined favorable proportions.
Both support the competition in Figure \ref{fig:candidate-roles}.

\begin{table}[!ht]
 \centering\small\setlength{\tabcolsep}{4pt}
 \caption{Surface-alias and threshold checks. Removed counts exclude candidate pairs equal after trimming whitespace and case folding. Favorable and coexistence percentages use this subset; the last column uses all events with the larger $10^{-5}$ threshold. OV denotes OneVision.}
 \label{tab:role-robustness}
 \begin{tabularx}{\linewidth}{Xlrrrr}
 \toprule
 Model & Group & Removed & Favorable & Coexist. & $10^{-5}$ fav.\\
 \midrule
 Qwen3-VL-2B & Correct & 23 & 69.72 & 69.76 & 70.32\\
 Qwen3-VL-2B & Incorrect & 1 & 60.72 & 68.97 & 60.22\\
 Ministral-3-3B & Correct & 20 & 57.14 & 78.80 & 57.51\\
 Ministral-3-3B & Incorrect & 8 & 52.14 & 79.14 & 51.80\\
 LLaVA-OV-1.5-4B & Correct & 98 & 55.75 & 73.35 & 54.96\\
 LLaVA-OV-1.5-4B & Incorrect & 3 & 59.99 & 73.75 & 60.32\\
 \bottomrule
 \end{tabularx}
\end{table}

\FloatBarrier
\subsection{Forward Verification and Answer-level Contribution of Role II}
\label{app:role-ii-validation}

We verify the roles with Qwen3-VL-2B in FP32 on a fixed set of 1,000
TextVQA questions with annotated answer regions. At the first answer
prediction, each probe starts from the same unmodified state, with the
prefix, candidate set $\mathcal C$, reference $g$, rival $r$, and baseline
role labels fixed. For each in-region visual token $j$, we add
$\epsilon(\boldsymbol v_{h,j}^{(\ell)}-\boldsymbol o_h^{(\ell)})/28$
to every attention-head output across all 28 language-model layers and
rerun the forward pass. We measure the logit-margin change and recompute
conditional probabilities over $\mathcal C$. Joint probability checks use
questions with $g,r\in\mathcal C$ and a log-probability tolerance of
$10^{-6}$. Match rates are computed within each question and averaged
equally across questions. Table \ref{tab:role-forward-validation} reports
$\epsilon=0.01$; a step-size check also uses $\epsilon=0.001$.

\input{tables/rebuttal_forward_validation}
The margin moves in the predicted direction in over 99.5\% of cases for
every role. Role II meets its full response criteria in 99.53\% of cases:
the rival probability falls and the reference-to-rival probability ratio
rises. When both probabilities fall, the rival's proportional decrease
is larger. Near-zero reference responses account for much of the gap
between full and margin matches for roles I and III.

For the equal-size draws in Figure \ref{fig:role-ii-validation}, we sample
100 correct and 100 incorrect analyzable questions from this FP32
evaluation with seeds 42, 43, and 44. Each draw samples without replacement;
different draws may overlap. Role II density divides the role count by all
in-region visual tokens for each question, including zero-density
questions, before averaging. The mean densities are 14.23\% and 6.87\%.
On the questions with $g,r\in\mathcal C$, baseline role-II densities are
12.75\%/7.61\% for correct/incorrect answers; counting only tokens that
also meet the full forward-response criteria gives 12.74\%/7.61\%.
Table \ref{tab:roles-full} reports the original three-model diagnostic
cohorts; these additional draws use the FP32 question groups.

The complete-answer masking experiment uses initially correct Qwen3-VL-2B
answers from the fixed 1,000-question pool. We assign roles at the first
answer position of the unmasked run, set attention logits for selected
in-region visual keys to $-\infty$ before softmax, and regenerate complete
answers. Figure \ref{fig:role-ii-validation}(b) pairs score drops from the
100\% unmasked baseline with event-averaged regional shares from the original
correct diagnostic cohort (Table \ref{tab:roles-full}). Removing role II lowers the
score to 83.44\%, showing its contribution to complete answers.

\FloatBarrier
\subsection{Spatial Attention and Candidate-response Comparisons}
\label{app:spatial-comparisons}

\begin{figure}[p]
 \centering\includegraphics[width=5.50in]{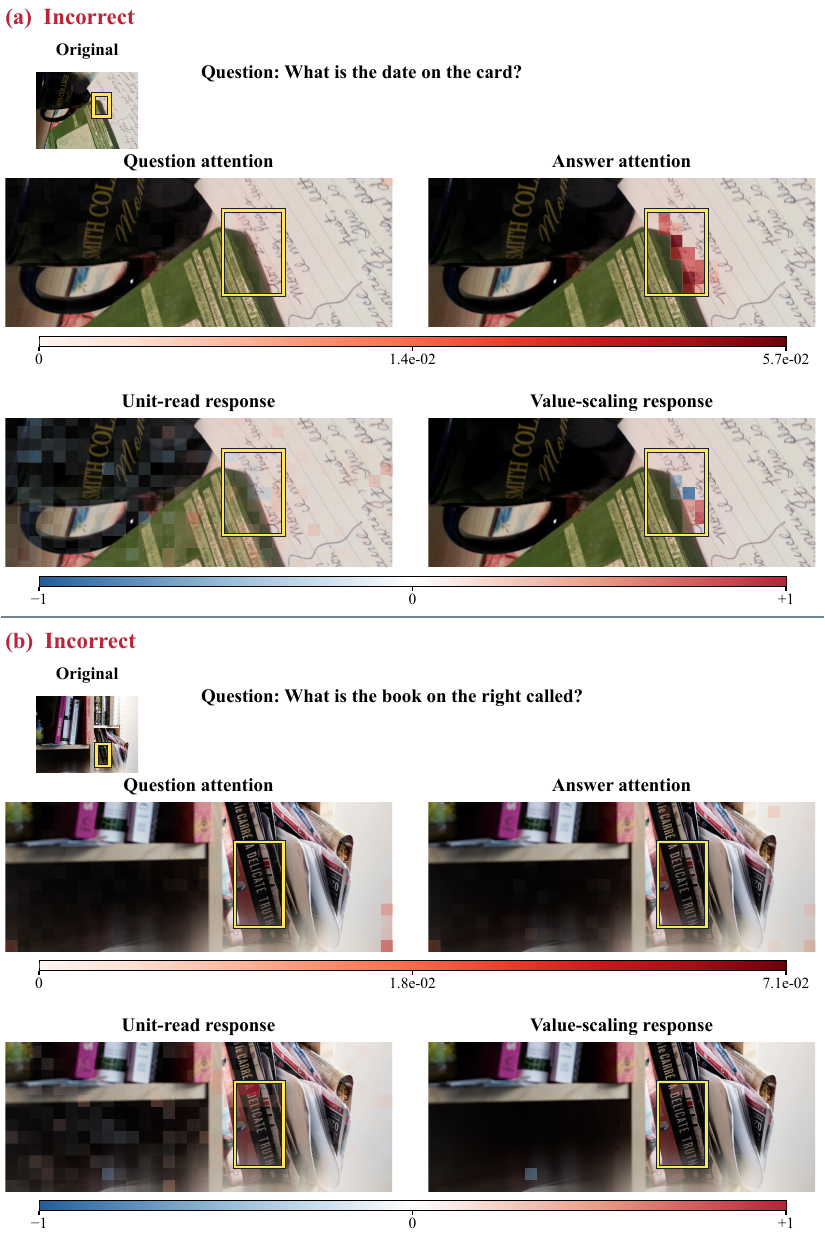}
 \caption{\textbf{Spatial evidence in two incorrect answers.}
 Top: visual-token-normalized attention. Bottom: signed responses divided by
 each map's maximum absolute value. Each row shares a scale. Gold boxes locate
 reference regions; red/blue responses favor the reference/rival.}
 \label{fig:patch-spatial-incorrect}\label{fig:patch-spatial}
\end{figure}

\begin{figure}[p]
 \centering\includegraphics[width=5.50in]{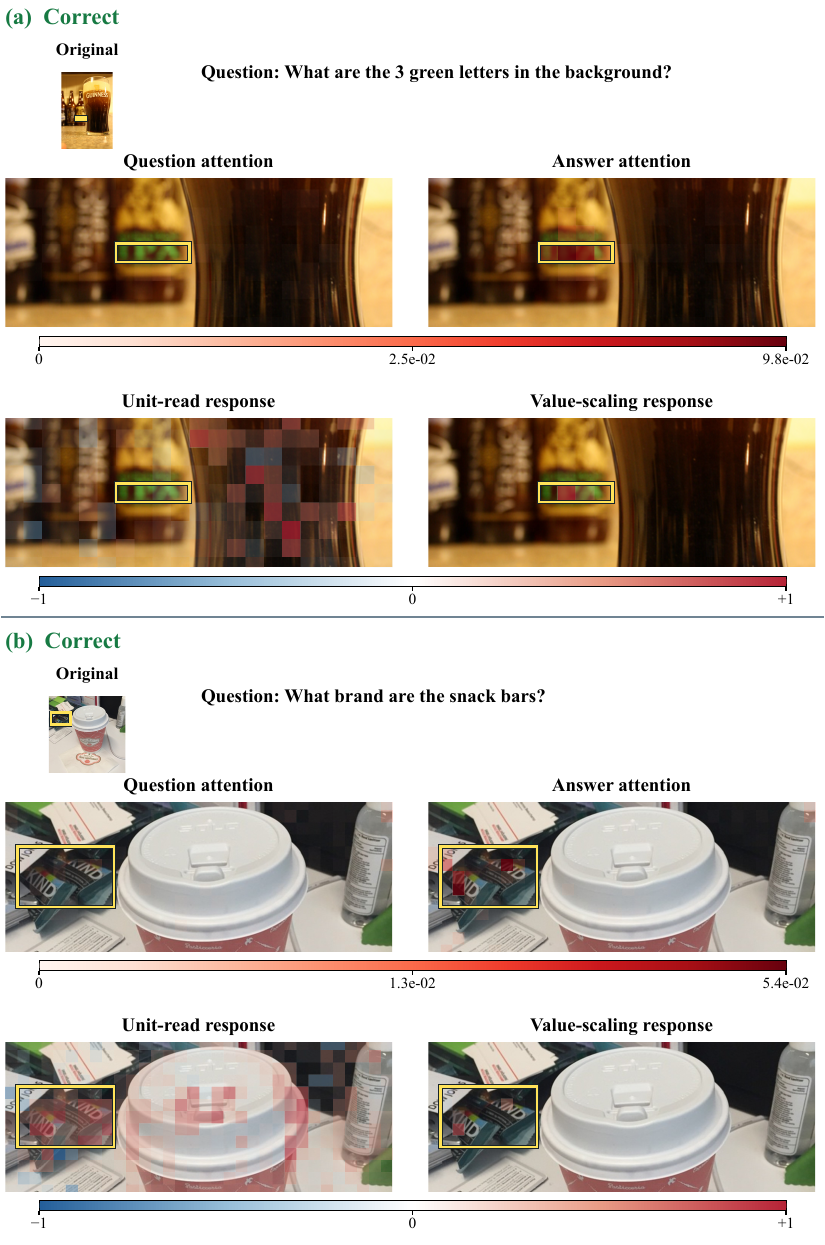}
 \caption{\textbf{Spatial evidence in two correct answers.}
 Layout and color conventions follow Figure \ref{fig:patch-spatial-incorrect}.
 Each row shares a color scale. Response maps are normalized by their maximum
 absolute values. Gold boxes locate reference regions; headers give the questions.}
 \label{fig:patch-spatial-correct}
\end{figure}

Figures \ref{fig:patch-spatial-incorrect} and
\ref{fig:patch-spatial-correct} compare four Qwen examples using the
original image, question attention, answer attention, and two signed
candidate-response maps. Question and answer attention are each normalized over visual tokens
and share a square-root color scale. The map labeled $D$ measures the
local change in $z_g-z_r$ when a head output moves toward a visual token's
value, as in Equation \ref{eq:pair-response-derivation}. The map labeled $q$
measures the change when that token's value is scaled at fixed attention.
These figure labels denote the two interventions; SPEAR's $D_j(a,b)$ is a
normalized selection score, and $q_c$ is a candidate probability.
Responses sum heads and average layers. Each response map is divided by
its maximum absolute value; each pair shares the symmetric range $[-1,1]$.
Their spatial patterns show how attended content affects the reference
candidate relative to its rival.

\FloatBarrier

\section{Evaluation Details and Full Results}
\label{app:full-evaluation}

The transfer evaluation compares Qwen3-VL-2B/4B, Ministral-3-3B/8B,
LLaVA-OneVision-1.5-4B/8B, and Qwen3.5-2B on POPE-COCO,
CHAIR, MME, and AMBER. Shared selection and calibration parameters stay
fixed, with layer windows mapped to each architecture.
Table \ref{tab:transfer-results} tests model size within families and
architecture transfer across families. We report adversarial POPE-COCO
accuracy/F1, two CHAIR rates, three MME scores, and AMBER score for each
base/SPEAR pair.\label{sec:transfer}

\subsection{Datasets and Metric Definitions}

\input{tables/benchmark_counts}
Table \ref{tab:benchmark-counts} lists the image and instance counts for
each benchmark. Across its three subsets, POPE-COCO contains 4,500 positive
and 4,500 negative questions. POPE-GQA contains 18,525 positive and 4,500
negative questions across the same three settings.

Table \ref{tab:capability-results} compares visual capabilities: MME's ten
perception and four cognition tasks, ARO's relation/attribute and word-order
tests, and AMBER's open and discriminative judgments. AMBER averages
$100-\mathrm{CHAIR}$ and discriminative F1; Cover measures object coverage
\citep{wang2024amber}. ARO and AMBER use percentage scales.

POPE measures yes/no object existence on COCO and GQA images, with random,
popular, and adversarial negative-object subsets. Its primary comparison
uses accuracy and F1 for each negative-object subset; the complete record
also retains precision, recall, and yes-response ratio. CHAIR measures object hallucination in generated
captions: the sentence-level rate is the fraction of captions with at
least one hallucinated object, and the instance-level rate is the fraction
of mentioned object instances that are hallucinated. CHAIR evaluation
uses a maximum of 256 new tokens.

Object recall measures the fraction of reference object categories mentioned
in the generated captions, describing their coverage of image content.

AMBER separates generative hallucination, hallucinated-answer frequency,
and object coverage from discriminative accuracy and F1 across existence,
attributes, and relations. Its overall score is the arithmetic mean of
$100-\mathrm{CHAIR}$ and discriminative F1, both on a percentage scale.
MME reports total, perception, and cognition scores separately.
ARO tests Visual Genome attribution/relation and COCO/Flickr30k caption
word-order discrimination.
MMHal-Bench uses GPT-5.6 Terra through the OpenRouter API to score
answers and hallucination rates with a shared prompt.

Table \ref{tab:mmhal-summary} gives all reported MMHal-Bench aggregate
results, supplementing the five-method category visualization. Method
selection for each panel uses the corresponding aggregate score. Radar
spokes divide scores by the per-metric maximum across all reported
methods, preserving a common zero origin. Red axis labels identify
SPEAR's best results, including ties.
\input{tables/mmhal_summary}

\subsection{Baseline Methods}
\label{app:baseline-settings}

We compare against ten baselines: greedy decoding, beam search, nucleus
sampling, visual contrastive decoding (VCD) \citep{leng2024vcd}, over-trust
penalty and retrospection-allocation (OPERA) \citep{huang2024opera}, object
hallucination reduction via adaptive focal-contrast decoding (HALC)
\citep{chen2024halc}, inter-modality correlation calibration decoding
(IMCCD) \citep{li2025imccd_v2}, dynamic correction decoding (DeCo)
\citep{wang2025deco}, LVLMs-Saliency \citep{zhang2026saliency}, and
HulluEdit \citep{lin2026hulluedit}.

VCD
contrasts the image with a perturbed visual condition; OPERA combines
over-trust penalty with retrospection-allocation; HALC uses adaptive
focal-contrast decoding. DeCo uses intermediate-layer predictions for
dynamic correction. LVLMs-Saliency uses saliency-guided rejection
sampling and local context refocusing.
HulluEdit performs evidence-consistent subspace editing. IMCCD uses its
2025 second preprint version.

\subsection{Ablations, Layer Selection, and Efficiency}
\label{app:ablation-details}

The five conditions in Table \ref{tab:ablation-results} use the same
candidate-response and calibration definitions. Equal-rate selection
redistributes the full method's selected-token count across nonempty
roles using the allocation in Appendix \ref{app:matched-count}.
The suppression-removal control deletes both suppression roles from the
full selection. Positive-evidence-only selection retains tokens with
positive mean $D(a,b)$ for natural challenger $a$ against original winner
$b$. Both removal controls keep the original proposal-attention
normalization. Table \ref{tab:ablation-results} reports POPE-COCO adversarial
F1 and CHAIR rates for all five conditions on both models. Table
\ref{tab:hyperparameters} reports seven-point CHAIR-500 scans with
suppression retention $2f$.

Layer-window selection
requires at least 95\% mean expanded reference-token recall in each
development correctness group, then minimizes mean
token retention. On the recheck split, the selected Qwen/LLaVA windows
retain 47.43\%/48.22\% of visual tokens while covering 96.33\%/97.53\%
of reference tokens. Table \ref{tab:layer-recheck} compares selected,
fixed-study, and full-layer windows.

\begin{table}[!t]
 \caption{\textbf{Layer-window recheck on TextVQA.} Coverage is the percentage
 of reference-region tokens retained; retention is the percentage of all
 visual tokens selected. Both use the expanded proposal and event means.
 Layer indices are one-based.}
 \label{tab:layer-recheck}
 \centering\small\setlength{\tabcolsep}{5pt}
 \begin{tabular*}{\linewidth}{@{\extracolsep{\fill}}llcrr@{}}
 \toprule
 Model & Window & Layers & Coverage (\%) & Retention (\%)\\
 \midrule
 Qwen3-VL-2B & Search choice & 19--20 & 96.33 & 47.43\\
 & Fixed study & 18--21 & 96.91 & 49.08\\
 & All layers & 1--28 & 98.95 & 76.57\\
 \midrule
 LLaVA-OV-1.5-4B & Search choice & 24 & 97.53 & 48.22\\
 & Fixed study & 23--27 & 98.87 & 65.31\\
 & All layers & 1--36 & 99.61 & 87.53\\
 \bottomrule
 \end{tabular*}
\end{table}

Efficiency compares greedy, VCD, full LVLMs-Saliency (SGRS+LocoRE), and
SPEAR on both backbones. Qwen also includes full-image and core-only
proposal variants. Runs use the same 100 COCO images,
batch size one, BF16 precision, and three rounds with exactly
256 output tokens per request. Timing includes image encoding, prefill,
candidate gradients, and recalibration.

Table \ref{tab:efficiency} reports first-token latency, mean decoding time,
total generation time, and peak allocated memory, including model weights.
Latencies are averaged over rounds and images; memory reports the maximum
per configuration. Similar memory peaks across the full-image, core-only,
and expanded-proposal variants reflect their shared model and cache state.
\input{tables/efficiency}

\subsection{Additional Related Literature}
\label{app:literature-context}
Attribution studies distinguish reading weights, content, and coordinate
sensitivity as explanatory quantities
\citep{sundararajan2017axiomaticattributiondeepnetworks,jain2019attentionexplanation,wiegreffe2019attentionexplanation}.

Complementary approaches use online self-calibration
\citep{chen2026onlineselfcalibrationhallucinationvisionlanguage}, visual evidence from
specialist models \citep{li-etal-2025-visual}, or intermediate-layer prediction
correction \citep{chuang2024doladecodingcontrastinglayers,wang2025deco}.
Attention intervention also addresses repetition, overconfidence, and
visual attention bias \citep{Jiang_2025_CVPR,Tang_2025_CVPR,xie2026ilvad}.
Other methods identify tokens for retention
\citep{kwon2026focusdontpruneidentifying}, steer representations at selected
layers \citep{li2025vista,Dang_2026_CVPR,wu2026revissparselatentsteering}, or
adapt intervention timing and context
\citep{zhang2026prefilltimeinterventionmitigatinghallucination,yin2026dynamicmultimodalactivationsteering}.
These routes motivate evaluation of both grounding and preservation of
answer content.

Gradient-based approaches examine candidate sensitivity and visual
dependence \citep{Wang_2026_CVPR,cheng2026crg}; spatial agreement and modality
balance inform attention adjustment
\citep{shukla2026sagesinkawaregroundeddecoding,Yu_2026}.
Positive and negative decoding paths contrast reinforced and degraded
visual conditions \citep{Jiang_2026_CVPR}.
SPEAR defines support and suppression through the signed response of
individual candidates to a specified local visual direction. The signed
comparison is retained even for evidence favoring the original winner.
The matched-count ablation isolates the preference for suppression from
an increase in the number of selected tokens.

\section{Captioning Case Studies}
\label{app:cases}

\begin{figure}[p]
 \centering\includegraphics[width=5.50in]{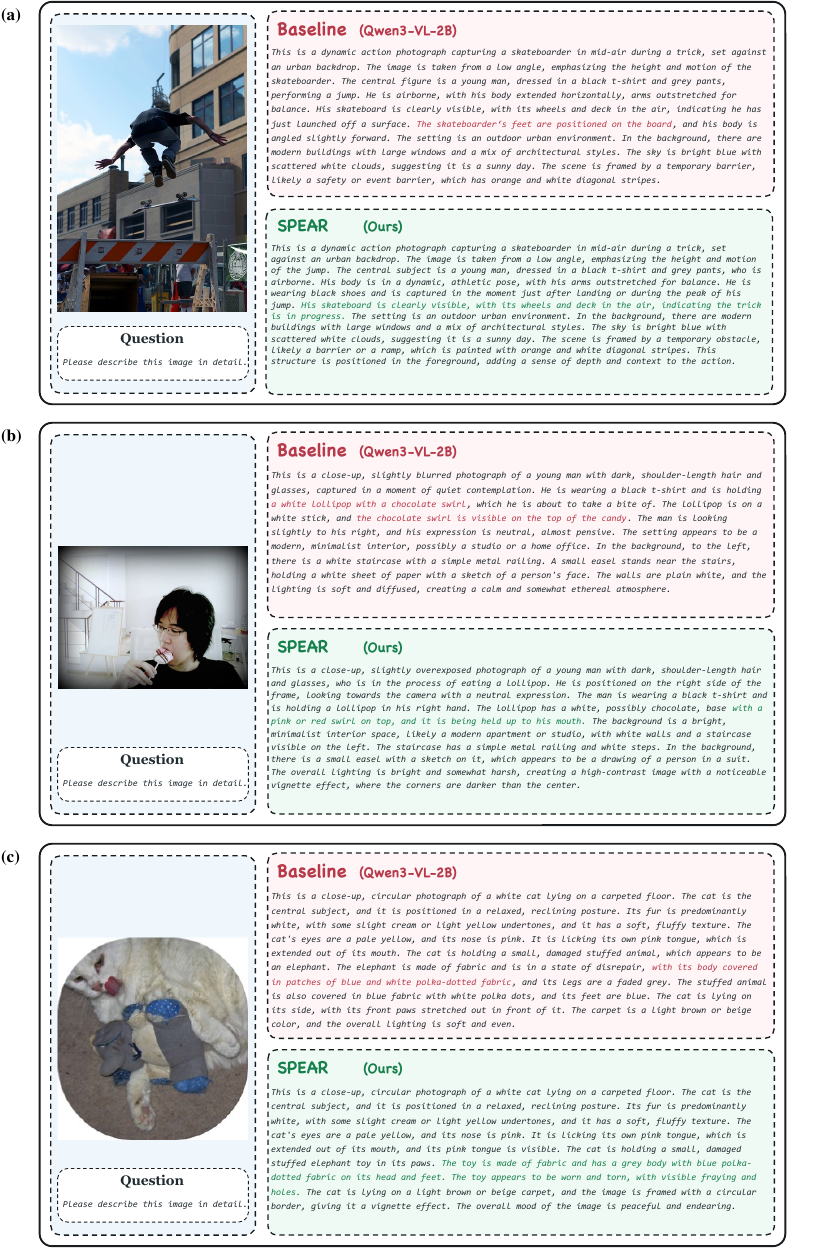}
 \caption{\textbf{Captioning cases with Qwen3-VL-2B.}
 Top to bottom: skateboard position, swirl appearance, and toy fabric.
 Red marks unsupported baseline statements; green marks corresponding
 image-grounded SPEAR descriptions.}
 \label{fig:caption-cases-qwen}
\end{figure}

Figure \ref{fig:caption-cases-qwen} shows three Qwen3-VL-2B captioning cases.
SPEAR describes the airborne skateboard, the swirl's visible color, and
the patterned head and feet of the toy. The highlighted corrections
address spatial relations and attribute assignment.

\begin{figure}[p]
 \centering\includegraphics[width=5.50in]{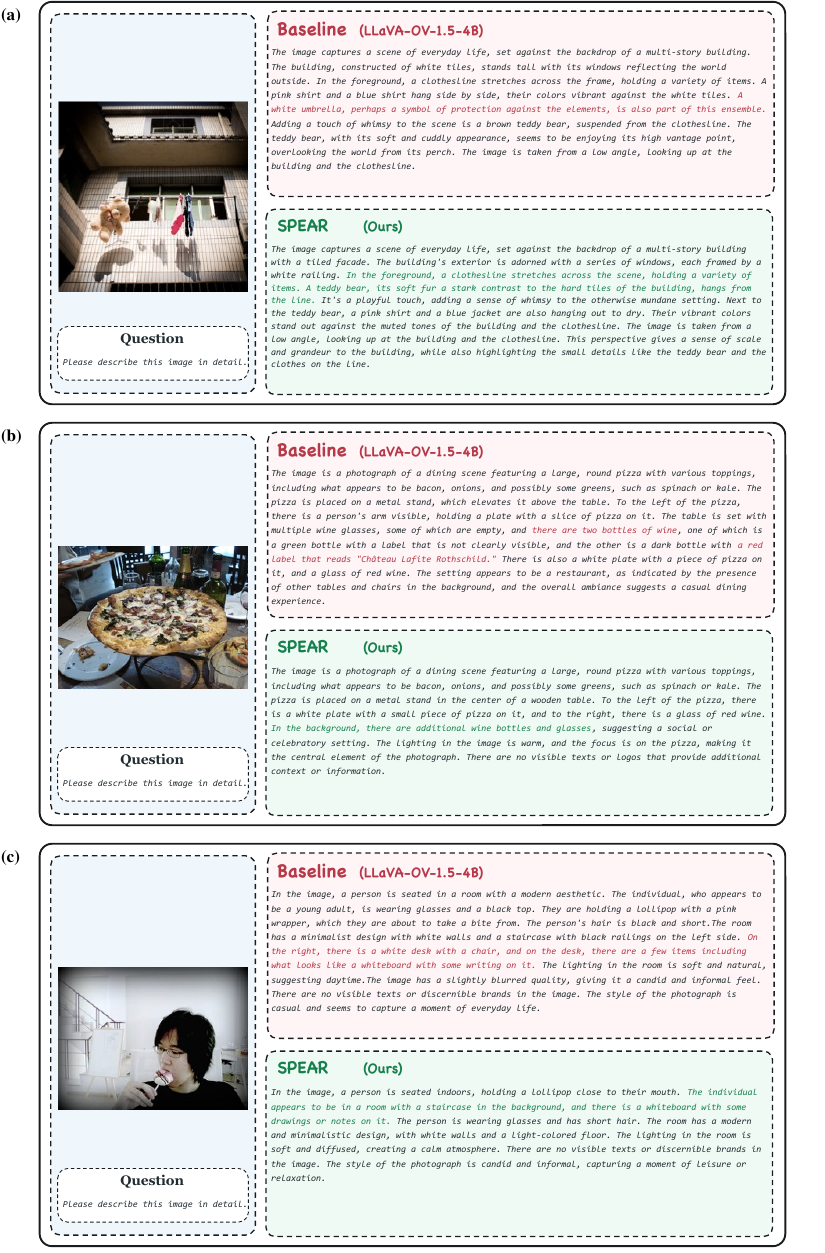}
 \caption{\textbf{Captioning cases with LLaVA-OneVision-1.5-4B.}
 Top to bottom: clothesline objects, wine-label details, and whiteboard location.
 Red and green highlights follow Figure \ref{fig:caption-cases-qwen}.}
 \label{fig:caption-cases-llava}
\end{figure}

Figure \ref{fig:caption-cases-llava} shows the corresponding
LLaVA-OneVision-1.5-4B cases. SPEAR removes the invented umbrella and
specific wine-label claim. It also drops the whiteboard-on-desk
description while retaining the staircase and whiteboard.

\FloatBarrier

%% file: tables/rebuttal_forward_validation.tex
\begin{table}[t]
 \caption{\textbf{Forward verification of visual-token roles.}
 Qwen3-VL-2B responses at perturbation strength $\epsilon=0.01$.
 Full match tests the reference response and margin direction together;
 role II also requires a decrease in the rival probability.
 Near-zero reference responses lie within the $10^{-6}$ log-probability
 tolerance. Rates (\%) are averaged within questions and then across questions.}
 \label{tab:role-forward-validation}
 \centering\small\setlength{\tabcolsep}{4pt}
 \begin{tabularx}{\linewidth}{lXrrr}
 \toprule
 Role & Expected response & Full match & Margin match & Near-zero $g$\\
 \midrule
 I & Reference rises; margin widens & 64.76 & 99.98 & 35.23\\
 II & Reference shows no clear rise; rival falls; margin widens & 99.53 & 99.53 & ---\\
 III & Reference rises; margin narrows & 48.04 & 99.75 & 51.45\\
 IV & Reference shows no clear rise; margin narrows & 99.99 & 99.99 & ---\\
 \bottomrule
 \end{tabularx}
\end{table}

%% file: tables/benchmark_counts.tex
\begin{table}[!htb]
\caption{\textbf{Benchmark sample counts.} Image and instance counts used in evaluation.}
\label{tab:benchmark-counts}
\centering
\begin{tabular*}{0.75\linewidth}{@{\extracolsep{\fill}}lrr@{}}
\toprule
Benchmark & \# Images & \# Instances\\
\midrule
POPE-COCO & 500 & 9,000\\
POPE-GQA & 500 & 23,025\\
CHAIR-500 & 500 & 500\\
MMHal-Bench & 96 & 96\\
AMBER & 1,004 & 15,220\\
ARO & 12,603 & 82,695\\
MME & 1,187 & 2,374\\
\bottomrule
\end{tabular*}
\end{table}

%% file: tables/mmhal_summary.tex
\begin{table}[t]
\caption{MMHal-Bench aggregate results on Qwen3-VL-2B. The average answer
score is on the original 0-to-6 scale; hallucination rate is a percentage.
Colors and ranking follow Table \ref{tab:hallucination-results}.
Parentheses give changes from greedy in each displayed unit.}
\label{tab:mmhal-summary}
\centering\small\setlength{\tabcolsep}{3pt}
\begin{tabularx}{\linewidth}{@{}p{1.6in}YY@{}}
\toprule
\multicolumn{3}{l}{\textbf{MMHal-Bench}}\\
Method & Average score$\uparrow$ & Hallucination rate$\downarrow$\\
\midrule
\rowcolor{greedyrow}Greedy & 2.25 & 85.44\\
Beam search & 2.07 & 87.50\\
Nucleus sampling & 2.26 & 84.38\\
\midrule[.8pt]
VCD & 3.00 & 59.38\\
OPERA & 3.08 & 54.17\\
HALC & 2.43 & \textbf{46.88}\\
IMCCD & 2.93 & 60.42\\
DeCo & \underline{3.39} & \underline{51.04}\\
LVLMs-Saliency & 2.52 & 67.71\\
HulluEdit & 3.21 & 56.25\\
\midrule[.8pt]
\rowcolor{oursrow}\textbf{SPEAR (Ours)} & \textbf{3.50}\,{\fontsize{6.7}{7}\selectfont\textcolor{resultgain}{($\uparrow$1.25)}} & 52.08\,{\fontsize{6.7}{7}\selectfont\textcolor{resultgain}{($\downarrow$33.36)}}\\
\bottomrule\end{tabularx}
\end{table}

%% file: tables/efficiency.tex
\begin{table}[!t]
 \centering\fontsize{8.5}{10}\selectfont\setlength{\tabcolsep}{5pt}
 \caption{\textbf{Complete inference-cost measurements.} First-token latency, decoding time per output token, fixed 256-token generation time, and peak allocated memory. Lower values are better for all four metrics. SPEAR rows use the ablation highlight color.}
 \label{tab:efficiency}
 \begin{tabularx}{\linewidth}{lYYYY}
 \toprule
 Method & First token & Decode & Generation & Peak memory\\
 & (ms) & (ms/token) & (s) & (GiB)\\
 \midrule
 \multicolumn{5}{c}{\textbf{Qwen3-VL-2B}}\\
 \cmidrule(lr){1-5}
 Greedy & 58.022 & 26.955 & 6.932 & 4.391\\
 VCD & 116.376 & 54.674 & 14.058 & 4.563\\
 LVLMs-Saliency & 645.476 & 694.332 & 177.700 & 14.852\\
 \rowcolor{ablationrow} \textbf{SPEAR (Ours)} & \textbf{136.328} & \textbf{70.992} & \textbf{18.239} & \textbf{4.400}\\
 Full-image proposal & 135.157 & 71.182 & 18.287 & 4.400\\
 Core-only proposal & 132.801 & 68.987 & 17.724 & 4.400\\
 \midrule
 \multicolumn{5}{c}{\textbf{LLaVA-OneVision-1.5-4B}}\\
 \cmidrule(lr){1-5}
 Greedy & 82.666 & 31.425 & 8.096 & 9.612\\
 VCD & 163.807 & 62.791 & 16.175 & 9.866\\
 LVLMs-Saliency & 844.541 & 959.739 & 245.578 & 31.359\\
 \rowcolor{ablationrow} \textbf{SPEAR (Ours)} & \textbf{171.897} & \textbf{89.125} & \textbf{22.899} & \textbf{9.619}\\
 \bottomrule
 \end{tabularx}
\end{table}

%% file: appendices/protocol.tex
\section{Notation and Analysis Protocol}
\label{app:protocol}

We examine regional attention in Qwen3-VL-2B, Ministral-3-3B, and
LLaVA-OneVision-1.5-4B
\citep{bai2025qwen3vltechnicalreport,liu2026ministral3,an2025llavaonevision15fullyopenframework}
on 1,000 TextVQA image-question pairs
\citep{singh2019vqamodelsread}. The manually annotated answer-relevant
boxes released by \citet{zhang2025knowwhere} define a reference token
region $\mathcal R$; its source link appears in Section \ref{sec:analysis-setup}.
We compare attention per token in the reference region and ten
equal-sized background sets across layers and heads.

\subsection{Notation and Reference Quantities}

Table \ref{tab:notation} collects the quantities introduced in Sections
\ref{sec:analysis} and \ref{sec:approach}. Sets use calligraphic letters,
vectors use bold lowercase letters, and layer indices appear in
parenthesized superscripts. A visual token denotes a spatial token after
the model's image preprocessing and visual merging operations.

\begin{table}[ht]
 \centering\small
 \caption{Notation used in the response analysis and SPEAR. The
 diagnostic reference region and online proposal have different roles.}
 \label{tab:notation}
 \begin{tabularx}{\linewidth}{lX}
 \toprule
 Symbol & Definition\\
 \midrule
 $\mathcal V,\mathcal J$ & Language vocabulary and spatial visual-token indices.\\
 $\boldsymbol z,\boldsymbol p$ & Next-token logits and full-vocabulary probabilities.\\
 $\mathcal C,\mathcal C_{\rm probe}$ & Natural candidate set and expanded offline probe set.\\
 $\pi_c,m_c$ & Frozen candidate weight and centered score for candidate $c$.\\
 $\boldsymbol o_h^{(\ell)},\boldsymbol v_{h,j}^{(\ell)}$ & Current-query head output and visual-token value.\\
 $\Gamma,\Delta\Gamma$ & Raw local candidate response and pairwise margin response.\\
 $G_j^{(\ell)},G_j,D_j$ & Normalized layer response, mean response, and pair comparison.\\
 $\mathcal R,\mathcal U,\mathcal P$ & Annotated region, matched background, and online proposal.\\
 $\mu_{\mathcal R,h}^{(\ell)},\boldsymbol w,\boldsymbol u$ & Regional attention mass, original weights, and target weights.\\
 $\alpha_j,\mathcal S_a$ & Full-proposal attention weight and selected token set.\\
 $\xi_a^{(\ell)},\rho_a,e_a$ & Layer evidence, agreement factor, and signed final evidence.\\
 $P_{\mathcal C},\boldsymbol q,\boldsymbol q'$ & Candidate mass, original and updated conditional distributions.\\
 $\eta,\kappa$ & Calibration step and conditional divergence budget.\\
 \bottomrule
 \end{tabularx}
\end{table}

The diagnostic pair $(g,r)$ uses a reference answer and a designated
competitor to explain observed decisions. The inference pair $(a,b)$
compares a natural challenger with the model's original highest-scoring
candidate. The inference procedure receives neither the diagnostic answer
nor its annotated region. The raw difference $\Delta\Gamma$ and normalized
algorithmic score $D$ are distinct quantities.

\subsection{Data and Manually Annotated Reference Regions}

TextVQA supplies the image-question pairs and human answers
\citep{singh2019vqamodelsread}. We use the regional extension released by
\citet{zhang2025knowwhere}, which contains 4,370 single-region questions
from TextVQA validation. The human-annotated boxes define our reference
regions; the dataset is available at
\url{https://huggingface.co/datasets/jrzhang/TextVQA_GT_bbox}.

Each source box in $(x,y,w,h)$ coordinates is clipped to the image and mapped
to visual tokens whose spatial centers fall inside it. Empty mappings
are excluded. Ten background sets $\mathcal U$ contain the same number
of tokens as $\mathcal R$ and exclude known annotated boxes and border
positions. Table \ref{tab:analysis-population} records the resulting
model-specific population and exclusions.

\begin{table}[t]
 \centering\small
 \caption{Analysis population and exclusion counts from the fixed
 1,000-record manifest. Missing events or regions denote unavailable valid
 extraction artifacts. The finite-probe subset contains 20 correct and
 20 incorrect events for each model.}
 \label{tab:analysis-population}
 \begin{tabularx}{\linewidth}{Xrrr}
 \toprule
 Quantity & Qwen & Ministral & LLaVA\\
 \midrule
 Correct events & 820 & 737 & 841\\
 Incorrect events & 88 & 171 & 83\\
 Missing valid event or region & 46 & 61 & 42\\
 Insufficient matched background & 26 & 22 & 23\\
 No token center inside reference box & 17 & 9 & 11\\
 Missing verified single-precision cache & 3 & 0 & 0\\
 Finite-probe subset & 40 & 40 & 40\\
 \bottomrule
 \end{tabularx}
\end{table}

\subsection{Answer-Level Response Analysis}
\label{app:answer-response-protocol}

Each analyzable question contributes one event using the model's generated
prefix. Correct answers are probed at the start of the extracted answer
span; incorrect answers are probed at the first token that departs from
all compatible reference-answer continuations. Compatible tokens extend
the actual prefix toward a reference answer, allowing case and surface
variants. Correctness follows the extracted answer's normalized match to
a reference supported by at least two annotators.

For correct answers, $g$ is the generated token. We select $r$ as the
highest-logit incompatible content token among the top 64, where a content
token contains a letter or digit and is not a special token. If none exists,
we use the highest-logit top-$8$ token different from $g$.
For incorrect answers, $r$ is the generated token and $g$ is the
highest-logit compatible token. These choices define the diagnostic pair
at the same original prefix.

Responses are computed in single precision (FP32), with the natural
top-$8$ set fixed from BF16 generation. The center uses this candidate
set, and diagnostic probes evaluate both $g$ and $r$.
Appendix \ref{app:additional-mechanisms} reports regional responses and
the surface-alias check across the three models.

\subsection{Regional Probes and Statistical Aggregation}

Finite probes use 20 correct and 20 incorrect events per model, each with
at least two regional tokens. Targets assign uniform weights to the
highest-attention 20\% of tokens, an equally sized random subset, or the
full reference region. Each event is probed at relative
layer depths $0.25,0.50,0.75,1.00$ and strengths
$\epsilon\in\{0.01,0.03,0.10\}$, yielding 480 directions per model.

The target and original margin responses, at one probed layer, are
\begin{equation}
 \begin{aligned}
 J_{\rm target}&=\sum_h\mu_{\mathcal R,h}^{(\ell)}
       \sum_{j\in\mathcal R}u_{h,j}^{(\ell)}\Delta\Gamma_{h,j}^{(\ell)}(g,r)\\
 J_{\rm base}&=\sum_h\mu_{\mathcal R,h}^{(\ell)}
       \sum_{j\in\mathcal R}w_{h,j}^{(\ell)}\Delta\Gamma_{h,j}^{(\ell)}(g,r),\qquad
 J_{\rm net}=J_{\rm target}-J_{\rm base}
 \end{aligned}
 \label{eq:probe-responses}
\end{equation}
Directions with $J_{\rm target}>10^{-7}$ and $J_{\rm net}<-10^{-7}$
define the subgroup in Figure \ref{fig:replacement-cost}(a). Membership
uses unmodified-state derivatives.
Actual change is the replayed difference in $z_g-z_r$.

Attention ratios first average heads and the ten matched backgrounds,
then take the base-two logarithm of regional/background density at each
layer. Averaging these logarithms over layers and events and exponentiating
gives the reported geometric mean. Candidate-role statistics first sum
heads with signs, average layers, and classify each regional token. Each
event receives equal weight in the reported role proportions.

Figure \ref{fig:attention} bootstraps event log ratios and exponentiates
the endpoints. Figure \ref{fig:replacement-cost}(a) first averages all
eligible directions within each event and then bootstraps those event
means. Both figures use 4,000 bootstrap resamples. Layer and proposal
curves use pointwise mean plus or minus 1.96 standard errors across events.
Event-level resampling preserves dependence among token responses.

%% file: appendices/implementation.tex
\section{Algorithm and Implementation Details}
\label{app:implementation}

\subsection{One Generation Step and Default Configuration}

For layer window $\mathcal L$, $H$ heads per layer, and visual index set
$\mathcal J$, mean attention is
$\bar A_j=(|\mathcal L|H)^{-1}\sum_{\ell\in\mathcal L}\sum_{h=1}^H A_{h,j}^{(\ell)}$.
Sort $j_1,\ldots,j_N$ by descending $\bar A_j$, with
$N=|\mathcal J|$. The core is the shortest prefix
$\mathcal P_0=\{j_1,\ldots,j_{n_0}\}$ satisfying
\begin{equation}
 n_0=\min\left\{n:\sum_{i=1}^{n}\bar A_{j_i}
                  \geq\tau_A\sum_{j\in\mathcal J}\bar A_j\right\},
 \qquad \mathcal P=\mathcal P_0\cup\mathcal N_4(\mathcal P_0)
 \label{eq:proposal}
\end{equation}
Here $\tau_A=0.90$ thresholds cumulative visual attention, and
$\mathcal N_4$ adds one step of four-neighbor expansion.
Fixed spatial identifiers break attention ties.

For each candidate pair, $n_i$ is the number of tokens in role $i$ and
$f_i$ is its retention rate. The selected union $\mathcal S_a$ contains
the top $\lceil f_i n_i\rceil$ tokens from each nonempty role, ranked by
$|D_j(a,b)|$; empty roles contribute no tokens.

\begin{samepage}
Algorithm \ref{alg:caveat} specifies a next-token decision at a fixed
prefix. Table \ref{tab:configuration} records the default design. The
candidate gradients include the output projection and downstream computation.
The layer window controls which head outputs receive probes, while the
model's forward computation remains complete.
\par\end{samepage}

\begin{algorithm}[t]
 \caption{SPEAR at one generation step}
 \label{alg:caveat}
 \begin{algorithmic}[1]
 \Require Image $\boldsymbol I$, question $\boldsymbol x$, generated prefix
 $\widehat{\boldsymbol y}_{<t}$, fixed model $\theta$
 \Ensure Next token $\widehat y_t$ and updated generated prefix
 \State Run the original forward pass and retain logits, attention, head outputs, and values
 \State Construct natural $\mathcal C=\operatorname{TopK}(\boldsymbol z)$ and
 $b=\arg\max_{c\in\mathcal C}z_c$, with $K=8$
 \State Form $\mathcal P$ from cumulative attention and spatial expansion
 (Equation \ref{eq:proposal})
 \If{$\mathcal P$ is empty or its attention mass is zero}
   \State Decode from the original distribution and return
 \EndIf
 \State Freeze $\pi_c$ and compute $\Gamma_{h,j}^{(\ell)}(c)$ for $j\in\mathcal P$
 \State Compute signed head sums, common layer scales, $G$, and $D$
 (Equation \ref{eq:method-normalization})
 \State Set $e_b\gets0$
 \For{each $a\in\mathcal C\setminus\{b\}$}
  \State Classify the four mirrored support/suppression roles with threshold $\delta$
  \State Select the top $\lceil f_i n_i\rceil$ in each role by $|D|$, with
  $(f_1,f_2,f_3,f_4)=(0.05,0.10,0.05,0.10)$
  \State Form $\mathcal S_a$ and compute signed $e_a$
  (Equations \ref{eq:app-layer-evidence} and \ref{eq:app-rho})
 \EndFor
 \If{$\max_{a\ne b}e_a>0$}
  \State Set $\eta\gets\eta_{\max}$ and form $\boldsymbol q_\eta$
  \If{$D_{\rm KL}(\boldsymbol q_\eta\|\boldsymbol q)>\kappa$}
   \State Bisect $[0,\eta_{\max}]$ and retain the largest tested feasible step
  \EndIf
  \State Construct $\boldsymbol p'$ using Equation \ref{eq:app-calibration}
 \Else
  \State Set $\boldsymbol p'\gets\boldsymbol p$
 \EndIf
 \State Decode $\widehat y_t$ with the original decoding rule, release the graph,
 and extend the prefix
 \end{algorithmic}
\end{algorithm}

\begin{table}[t]
 \centering\small\setlength{\tabcolsep}{5pt}
 \caption{\textbf{SPEAR hyperparameters and inference configuration.}
 Qwen3-VL-2B-Instruct defaults used in the reported evaluations.
 Retention is applied separately to each role.}
 \label{tab:configuration}
 \begin{tabularx}{\linewidth}{llX}
 \toprule
 Component & Symbol & Value or configuration\\
 \midrule
 Probed layers & $\mathcal L$ & 18--21, one-based; all 16 heads.\\
 Proposal mass & $\tau_A$ & 0.90, then one four-neighbor step.\\
 Candidates & $K$ & 8, selected from current logits.\\
 \rowcolor{ablationrow} Support retention & $f$ & 0.05 for each support role.\\
 \rowcolor{ablationrow} Suppression retention & $\min(2f,1)$ & 0.10 for each suppression role.\\
 Response threshold & $\delta$ & $10^{-7}$.\\
 Scale floor & $\epsilon_s$ & $10^{-7}$.\\
 Agreement stabilizer & $\epsilon_\rho$ & $10^{-12}$.\\
 Maximum update & $\eta_{\max}$ & 1.\\
 \rowcolor{ablationrow} Conditional KL budget & $\kappa$ & 0.0025.\\
 CHAIR generation limit & & 256 new tokens.\\
 Model parameters & $\theta$ & Frozen; no training or parameter update.\\
 \bottomrule
 \end{tabularx}
\end{table}

For the default rates, exact integer quotas are
$\lfloor(n_i+19)/20\rfloor$ for support and
$\lfloor(n_i+9)/10\rfloor$ for suppression. Tokens with near-zero pair
differences are excluded, empty roles have zero quota, and small nonempty
roles retain at least one token. No global quota truncates the union, and
no extra factor multiplies the selected suppression values.

Diagnostic analysis uses a shared 20\% retention rate for each role.
The archived implementation computes full-image responses before filtering.
SPEAR assigns 5\% to support roles and 10\% to suppression roles, with
proposal-first contractions to reduce patchwise computation.

\subsection{Equal-rate Control with Matched Selection Count}
\label{app:matched-count}

For each candidate pair, let $N_a=|\mathcal S_a|$ be the total selected by
SPEAR, let $n_i$ be the four role capacities, and set $l_i=1[n_i>0]$.
The control chooses continuous quotas
$k_i^*=\min(n_i,\max(l_i,t_0n_i))$ with $\sum_i k_i^*=N_a$, where
$t_0$ is a shared retention fraction. Such quotas exist because
$\sum_i l_i\leq N_a\leq\sum_i n_i$. Exact rational arithmetic fixes
any proportional quota below one to one and recomputes $t_0$ from the
remaining count and capacity until all lower bounds hold.

Take $\lfloor k_i^*\rfloor$ and assign the remaining units to the largest
fractional remainders among nonfull groups. A tied remainder is resolved
by the identifier of the physical group's next unselected token in its
$|D|$ ordering. The control preserves the exact total count, capacity
bounds, one token per nonempty group, and exchange symmetry. It changes
allocation across roles while retaining within-role ranking, proposal
weights, and downstream calibration.

\subsection{Model Adapters, Numerical Handling, and Cost}

The Qwen layer rule uses original attention averaged over layers 18 to 21
and all heads. Spatial expansion operates on the patch-coordinate grid
and excludes padding and separators. Other architectures require explicit
mappings for spatial tokens, query heads, and value heads. Grouped-query
attention repeats each value head only for its associated query heads.
Qwen3.5 patchwise analysis uses its full-attention layers.
Table \ref{tab:transfer-results} compares the evaluated backbones and model sizes.

Zero proposal mass, an empty candidate comparison, or absence of positive
challenger evidence returns the original distribution. Calibration uses
log-sum-exp arithmetic, and nonfinite responses invalidate a run. End-of-sequence and length
termination follow the original decoder. Bisection returns the feasible
lower endpoint, keeping the update within the KL budget.

For $N$ visual tokens, restricting directional inner products to
$|\mathcal P|$ positions reduces their spatial dimension from $N$ to
$|\mathcal P|$. The candidate gradient computations still traverse the
original network. End-to-end timing includes both gradient computation
and the restricted patchwise contractions.
Each generation step computes responses at its current prefix.

Recentering already centered responses with the same frozen weights is
an identity (Proposition \ref{prop:binary-degeneracy}). A different center
preserves raw pair differences but changes individual signs and possibly
the normalization scale. SPEAR fixes the candidate set and center weights
at the current decision state.

%% file: appendices/mathematical_proofs.tex
\newtheorem{caveatprop}{Proposition}[section]
\newtheorem{caveatcor}[caveatprop]{Corollary}

\section{Mathematical Properties of the Response Scores and Calibration}
\label{app:mathematical-properties}

This appendix establishes the local meaning of the response score, the
constraints imposed by regional attention redistribution, and exact properties
of the output update. The analysis fixes the current model state and
characterizes candidate responses, evidence selection, and probability
changes under the stated operations.

\subsection{Notation and assumptions}
\label{app:math-notation}

We fix an image, a prompt, a generated prefix, and its unmodified forward pass.
Let $\boldsymbol{z}\in\mathbb R^{|\mathcal V|}$ be the next-token logits and
$\boldsymbol{p}=\operatorname{softmax}(\boldsymbol{z})$. The candidate set $\mathcal C\subseteq\mathcal V$ is
selected from this pass and is held fixed during each local probe. In the
current configuration, $\mathcal C$ is the natural top-$8$ set. Define
\begin{equation}
  \pi_c=\frac{\exp z_c}{\sum_{k\in \mathcal C}\exp z_k},\qquad
  m_c=z_c-\sum_{k\in \mathcal C}\pi_k z_k,\qquad c\in \mathcal C
  \label{eq:app-frozen-center}
\end{equation}
where $\boldsymbol\pi$ is evaluated at the unmodified pass and treated as a constant when
differentiating $m_c$. This convention also freezes the candidate selection
operation; no derivative through top-$K$ is taken.

For a layer $\ell$ and a head $h$, let
$\boldsymbol{o}_h^{(\ell)}\in\mathbb R^{d_h}$ be the attention output for the current query,
and let $\boldsymbol{v}_{h,j}^{(\ell)}\in\mathbb R^{d_h}$ be the value vector at visual token
$j$. The output $\boldsymbol{o}_h^{(\ell)}$ includes the contributions of all tokens visible
to that head, including nonvisual tokens. The response is
\begin{equation}
 \Gamma_{h,j}^{(\ell)}(c)
 =\left\langle\nabla_{\boldsymbol{o}_h^{(\ell)}}m_c,
                  \boldsymbol{v}_{h,j}^{(\ell)}-\boldsymbol{o}_h^{(\ell)}\right\rangle
 \label{eq:app-gamma}
\end{equation}
The gradient includes the output projection and the downstream network.
We assume differentiability at the probed state, and hold the intervention
direction and value vectors fixed at that state. Probability results below
assume finite logits. Equivalently, the analysis restricts them to the positive
support of a distribution without introducing probability on a zero-mass
candidate.

\subsection{Local response and candidate comparison}
\label{app:local-response}

\begin{caveatprop}[Local derivative and conditional log probability]
\label{prop:gamma-local}
Fix a layer, a head, and a visual token, and suppress their indices. Consider
the head-output probe
\begin{equation}
 \boldsymbol{o}(t)=\boldsymbol{o}+t(\boldsymbol{v}_j-\boldsymbol{o})
 \label{eq:app-output-probe}
\end{equation}
Let $z_c(t)$ be the resulting downstream logits and let
$q_c(t)=\exp z_c(t)/\sum_{k\in \mathcal C}\exp z_k(t)$ on the fixed set $\mathcal C$.
Then, at $t=0$,
\begin{equation}
\begin{aligned}
 \Gamma_j(c)
 &=\left.\frac{d m_c(t)}{dt}\right|_{0}
  =\left.\frac{d\log q_c(t)}{dt}\right|_{0},
  \\
 \Gamma_j(a)-\Gamma_j(b)
 &=\left.\frac{d(z_a(t)-z_b(t))}{dt}\right|_{0}
  =\left.\frac{d\log(p_a(t)/p_b(t))}{dt}\right|_{0}
\end{aligned}
\label{eq:app-gamma-logq}
\end{equation}
Moreover, $\sum_{c\in \mathcal C}\pi_c\Gamma_j(c)=0$.
\end{caveatprop}

\begin{proof}
Write $u_c=\left.dz_c(t)/dt\right|_0$. Since $\boldsymbol\pi$ is fixed, the chain
rule gives
\begin{equation}
 \left.\frac{dm_c(t)}{dt}\right|_0
 =u_c-\sum_{k\in \mathcal C}\pi_k u_k
 =\left\langle\nabla_{\boldsymbol o}m_c,\boldsymbol{v}_j-\boldsymbol{o}\right\rangle
 =\Gamma_j(c)
 \label{eq:app-u-center}
\end{equation}
Independently, differentiation of the log-sum-exp in $\log q_c(t)$ yields
\begin{equation}
 \left.\frac{d\log q_c(t)}{dt}\right|_0
 =u_c-\sum_{k\in \mathcal C}q_k(0)u_k
\end{equation}
Since $\boldsymbol q(0)=\boldsymbol\pi$, this proves the first claim. Subtracting the expressions
for $a$ and $b$ cancels their common center and gives $u_a-u_b$.
The identity $\log(p_a(t)/p_b(t))=z_a(t)-z_b(t)$ holds for the full-vocabulary
softmax, so it has the same derivative. Finally,
\begin{equation}
 \sum_{c\in \mathcal C}\pi_c\Gamma_j(c)
 =\sum_c\pi_cu_c-
   \left(\sum_c\pi_c\right)\left(\sum_k\pi_ku_k\right)=0
\end{equation}
\end{proof}

The equality with a conditional log-probability derivative is a statement
at the unmodified state. In general, $m_c(t)$ and $\log q_c(t)$ are different
functions at finite $t$. Likewise, an individual $\Gamma_j(c)$ need not equal
the derivative of the raw logit $z_c$ or of the full-vocabulary log probability
$\log p_c$. Only the pair difference in
Equation \ref{eq:app-gamma-logq} eliminates the choice of a common center.

\paragraph{Diagnostic tokens outside the natural candidate set.}
The archived mechanism analyses probe tokens in a larger set
$\mathcal C_{\rm probe}\supseteq \mathcal C$, including a gold token outside the natural
top-$K$ set. For any such token, define
$m_c=z_c-\sum_{k\in \mathcal C}\pi_kz_k$ using the same center over $\mathcal C$.
Equation \ref{eq:app-u-center} and the local derivative of $m_c$ remain
valid, and subtracting two probed responses still gives the logit-margin
derivative, whether or not either token belongs to $\mathcal C$. However,
$\exp z_c/\sum_{k\in \mathcal C}\exp z_k$ is not a candidate conditional
probability when $c\notin \mathcal C$; the conditional log-probability identity
in Proposition \ref{prop:gamma-local} is restricted to $c\in \mathcal C$.
The weighted-centering identity likewise sums over $\mathcal C$, not over the
expanded probe set. Online calibration uses the natural set $\mathcal C$ only and
does not receive or append a gold token.

Freezing the center is essential to the individual-score interpretation.
Differentiating the weights in $\sum_k\pi_k(t)z_k(t)$ as well adds the additional term
\begin{equation}
 \sum_k z_k(0)\pi'_k(0)
 =\operatorname{Cov}_{k\sim\boldsymbol\pi}\bigl(z_k(0),u_k\bigr)
\end{equation}
Differentiating the center subtracts the same extra quantity from every candidate response.
The pair differences remain unchanged, but the individual signs and
their conditional log-probability interpretation change.

\begin{caveatprop}[Recentring and the two-candidate degeneracy]
\label{prop:binary-degeneracy}
For a fixed probability vector $\boldsymbol\pi$, define
$T_{\boldsymbol\pi}(\boldsymbol r)_c=r_c-\sum_k\pi_kr_k$. Then $T_{\boldsymbol\pi}$ preserves all pair
differences, satisfies $T_{\boldsymbol\pi}(T_{\boldsymbol\pi}(\boldsymbol r))=T_{\boldsymbol\pi}(\boldsymbol r)$, and is invariant to a
common offset in $\boldsymbol r$. If $\mathcal C=\{a,b\}$, any centered response satisfies
\begin{equation}
 \Gamma_j(a)=\pi_b\Delta\Gamma_j(a,b),\qquad
 \Gamma_j(b)=-\pi_a\Delta\Gamma_j(a,b)
 \label{eq:app-binary}
\end{equation}
where $\Delta\Gamma_j(a,b)=\Gamma_j(a)-\Gamma_j(b)$.
\end{caveatprop}

\begin{proof}
Subtracting the same scalar from every component preserves pair differences.
The centered vector has $\boldsymbol\pi$-weighted mean zero, so a second centering changes
nothing. For a scalar $c_0$, the center of $\boldsymbol r+c_0\boldsymbol 1$ is the center of $\boldsymbol r$
plus $c_0$, which proves offset invariance. For two candidates,
Equation \ref{eq:app-u-center} becomes
\begin{equation}
 \Gamma_j(a)=u_a-(\pi_au_a+\pi_bu_b)=\pi_b(u_a-u_b)
\end{equation}
and similarly $\Gamma_j(b)=-\pi_a(u_a-u_b)$.
Equation \ref{eq:app-gamma-logq} identifies $u_a-u_b$ with
$\Delta\Gamma_j(a,b)$.
\end{proof}

With positive candidate probabilities and a zero sign threshold,
Equation \ref{eq:app-binary} excludes both
$\Gamma_j(a)\leq 0,\Delta\Gamma_j(a,b)>0$ and
$\Gamma_j(a)>0,\Delta\Gamma_j(a,b)<0$.
A candidate set with at least three elements avoids this forced binary
relationship. A nonzero numerical threshold places small positive
responses in a threshold-near category, even when the exact binary identity
holds.

Recentring already centered responses is an identity when the same $\boldsymbol\pi$ is
used. Recentring cached responses using a different $\boldsymbol\pi$ still preserves raw
pair differences, but may change individual signs and any subsequent
scale computed from those centered responses.

\subsection{Mass-preserving regional redistribution}
\label{app:regional-redistribution}

The probe in Equation \ref{eq:app-output-probe} moves a head output toward one
value vector. A regional redistribution is a different operation: it keeps
the total attention assigned to a region fixed and changes its internal
allocation. The following result specifies the relevant derivative.

\begin{caveatprop}[Target-minus-original response]
\label{prop:regional-response}
For one head, let $\mathcal R$ be a fixed set of visual tokens with original attention
mass $\mu_{\mathcal R}=\sum_{j\in \mathcal R}A_j>0$, and let $w_j=A_j/\mu_{\mathcal R}$.
Let $\boldsymbol u$ be any probability distribution on $\mathcal R$. Define
\begin{equation}
 A_j(t)=
 \begin{cases}
 \mu_{\mathcal R}\bigl((1-t)w_j+tu_j\bigr), & j\in \mathcal R,\\
 A_j, & j\notin \mathcal R
 \end{cases}
 \qquad 0\leq t\leq 1
 \label{eq:app-region-path}
\end{equation}
This path preserves nonnegativity, the region mass, and the total attention
mass. Its local response is
\begin{equation}
\begin{aligned}
 \left.\frac{dm_c(t)}{dt}\right|_0
 &=\mu_{\mathcal R}\left[\sum_{j\in \mathcal R}u_j\Gamma_j(c)
                  -\sum_{j\in \mathcal R}w_j\Gamma_j(c)\right]
  \\
 &=\mu_{\mathcal R}\sum_{j\in \mathcal R}u_j\widetilde\Gamma_j(c),\qquad
 \widetilde\Gamma_j(c)=
 \Gamma_j(c)-\sum_{k\in \mathcal R}w_k\Gamma_k(c)
\end{aligned}
\label{eq:app-target-minus-original}
\end{equation}
If the original region mass is zero, a redistribution preserving that mass
is a no-op.
\end{caveatprop}

\begin{proof}
The regional weights are a convex combination of two distributions, so their
sum is one and each weight is nonnegative. Region-exterior weights are
unchanged. Holding value vectors fixed at the probed state gives
\begin{equation}
 \left.\frac{d\boldsymbol o(t)}{dt}\right|_0
 =\mu_{\mathcal R}\sum_{j\in \mathcal R}(u_j-w_j)\boldsymbol{v}_j
\end{equation}
Since $\sum_{j\in \mathcal R}(u_j-w_j)=0$, subtracting $\boldsymbol{o}$ from every value in
this sum does not change it. Therefore the chain rule gives
\begin{equation}
\begin{aligned}
 \left.\frac{dm_c(t)}{dt}\right|_0
 &=\mu_{\mathcal R}\sum_{j\in \mathcal R}(u_j-w_j)
       \langle\nabla_{\boldsymbol o}m_c,\boldsymbol{v}_j-\boldsymbol{o}\rangle\\
 &=\mu_{\mathcal R}\sum_{j\in \mathcal R}(u_j-w_j)\Gamma_j(c)
\end{aligned}
\end{equation}
Expanding the difference and using $\sum_j u_j=1$ gives both expressions
in Equation \ref{eq:app-target-minus-original}. If $\mu_{\mathcal R}=0$, nonnegative
regional attention weights summing to zero must all remain zero.
\end{proof}

For simultaneous probes of multiple heads in a single layer, with explicit
head strengths $0\leq\beta_h\leq1$, linearity of the directional derivative
gives
\begin{equation}
 \left.\frac{dm_c(t)}{dt}\right|_0
 =\sum_h\beta_h \mu_{\mathcal R,h}^{(\ell)}
     \sum_{j\in \mathcal R}(u_{h,j}^{(\ell)}-w_{h,j}^{(\ell)})\Gamma_{h,j}^{(\ell)}(c)
 \label{eq:app-multihead-region}
\end{equation}
Each head contribution is weighted by its original regional mass and
retains its sign. A weighted average of separate layer probes summarizes
those probes; interpreting it as one joint multilayer intervention additionally
requires an explicit intervention on the corresponding computation graph.
SPEAR uses these probes to construct evidence for output calibration.

\begin{caveatcor}[Positive responses do not guarantee a beneficial redistribution]
\label{cor:replacement-cost}
Even if a target regional distribution assigns mass only to tokens with
positive $\Gamma_j(c)$, the derivative in
Equation \ref{eq:app-target-minus-original} is negative in some cases.
\end{caveatcor}

\begin{proof}
Consider two regional responses $(4,10)$, original weights $(0.2,0.8)$,
and target weights $(0.3,0.7)$. Both responses are positive, but the original
weighted response is $8.8$ and the target weighted response is $8.2$.
The derivative is therefore $-0.6\mu_{\mathcal R}<0$.
\end{proof}

This algebraic example isolates the role of the original mixture: a
positive target improves the score when its response exceeds that of
the mixture it replaces.

\begin{caveatprop}[Finite-step remainder]
\label{prop:finite-remainder}
Let $\varphi$ denote a centered candidate score as a function of the intervened
head-output vector, and let $\boldsymbol{d}$ be a fixed intervention direction. If $\varphi$ is
twice differentiable on $\{\boldsymbol{o}+t\boldsymbol d:0\leq t\leq\tau\}$ and its Hessian has
operator norm at most $M$ there, then for $0\leq t\leq\tau$,
\begin{equation}
 |\varphi(\boldsymbol{o}+t\boldsymbol d)-\varphi(\boldsymbol{o})-t\nabla \varphi(\boldsymbol{o})^\top \boldsymbol{d}|
 \leq \frac{M}{2}t^2\|\boldsymbol{d}\|_2^2
 \label{eq:app-taylor-bound}
\end{equation}
\end{caveatprop}

\begin{proof}
Apply the integral form of Taylor's theorem to $g(t)=\varphi(\boldsymbol{o}+t\boldsymbol d)$:
\begin{equation}
 g(t)-g(0)-tg'(0)=\int_0^t(t-s)g''(s)\,ds
\end{equation}
Since $g''(s)=\boldsymbol{d}^\top\nabla^2\varphi(\boldsymbol{o}+s\boldsymbol d)\boldsymbol{d}$, its absolute value is at most
$M\|\boldsymbol{d}\|_2^2$. Integrating $(t-s)$ gives the stated bound.
\end{proof}

The remainder controls the difference between the local prediction and
the finite intervention. The mechanism probes therefore report both
intervention strength and measured downstream logit changes.

\paragraph{Conditional-probability interpretation.}
All gradients are evaluated at $t=0$. For the conditional candidate
probability $q_c(t)=\exp z_c(t)/\sum_{k\in\mathcal C}\exp z_k(t)$,
differentiability yields
\begin{equation}
 \begin{aligned}
 m_c(t)&=m_c(0)+t\Gamma_{h,j}^{(\ell)}(c)+o(t)\\
 \left.\frac{d\log q_c(t)}{dt}\right|_{t=0}
 &=z'_c(0)-\sum_{k\in\mathcal C}\pi_k z'_k(0)
 =\Gamma_{h,j}^{(\ell)}(c),\qquad c\in\mathcal C
 \end{aligned}
 \label{eq:response-interpretation}
\end{equation}

\subsection{Signed aggregation and common normalization}
\label{app:normalization}

For a common proposal $\mathcal P$, define
\begin{equation}
\begin{aligned}
 X_j^{(\ell)}(c)&=\sum_h\Gamma_{h,j}^{(\ell)}(c),\\
 \sigma^{(\ell)}&=\operatorname{median}_{j\in \mathcal P}
       \sqrt{\frac{1}{K}\sum_{c\in \mathcal C}X_j^{(\ell)}(c)^2},\qquad
 s^{(\ell)}=\max(\sigma^{(\ell)},\epsilon_s),\\
 G_j^{(\ell)}(c)&=X_j^{(\ell)}(c)/s^{(\ell)},\qquad
 G_j(c)=\frac{1}{|\mathcal L|}\sum_{\ell\in \mathcal L}G_j^{(\ell)}(c),\qquad
 D_j(a,b)=G_j(a)-G_j(b)
\end{aligned}
\label{eq:app-normalized-scores}
\end{equation}
Here $\epsilon_s>0$ is fixed. We use $\Delta\Gamma$ for a raw response
difference and $D$ for the normalized algorithmic comparison.

\begin{caveatprop}[Properties of a common positive scale]
\label{prop:common-scale}
A positive scale common to all candidates and tokens of a layer preserves
the signs of $X_j^{(\ell)}(c)$ and of its pair differences. It also preserves
the identity $\sum_c\pi_cG_j^{(\ell)}(c)=0$.
If all $X_j^{(\ell)}(c)$ in a layer are multiplied by $t^{(\ell)}>0$, and
$\sigma^{(\ell)}\geq\epsilon_s$ and $t^{(\ell)} \sigma^{(\ell)}\geq\epsilon_s$, then all
normalized scores in that layer are unchanged.
\end{caveatprop}

\begin{proof}
Division by a positive scalar preserves signs, and the same scalar factors
out of every candidate difference and the $\boldsymbol\pi$-weighted sum. Root mean
square and median are positively homogeneous, so the transformed statistic
is $t^{(\ell)} \sigma^{(\ell)}$. Under the stated assumptions the denominator scales
by the same factor $t^{(\ell)}$ as the numerator, and their ratio is unchanged.
\end{proof}

Scale invariance holds in the regime specified above. Near the fixed
floor, its value affects the normalized magnitude. Normalization also
changes the relative weighting of layers, so the aggregate sign can
differ from that of the unnormalized sum. The resulting $G$ and $D$
serve as normalized scores for selection and calibration.

Signed head sums preserve cancellation: responses $g$ and $-g$ sum to zero.
Absolute-value aggregation yields $2|g|$, measuring magnitude and discarding
cancellation.

\subsection{Evidence weights and cross-layer agreement}
\label{app:agreement}

To expose exchange symmetry, we use pair subscripts: $\mathcal S_{ab}=\mathcal S_a$,
$\xi_{ab}^{(\ell)}=\xi_a^{(\ell)}$, and $e_{ab}=e_a$ when $b$ is the fixed winner.
For a candidate pair $(a,b)$ and its selected set $\mathcal S_{ab}\subseteq \mathcal P$, let
\begin{equation}
 \alpha_j=\frac{\bar A_j}{\sum_{k\in \mathcal P}\bar A_k},\qquad
 \xi_{ab}^{(\ell)}=\sum_{j\in \mathcal S_{ab}}\alpha_j
             \bigl(G_j^{(\ell)}(a)-G_j^{(\ell)}(b)\bigr)
 \label{eq:app-layer-evidence}
\end{equation}
The denominator for $\alpha$ is the entire proposal, irrespective of the
pair or the selected role. A zero-attention proposal yields no update.

\begin{caveatprop}[Shared-weight and agreement bounds]
\label{prop:agreement}
Suppose $\alpha_j\geq0$ and $\sum_{j\in \mathcal P}\alpha_j=1$. Set
$a_{\mathcal S}=\sum_{j\in \mathcal S_{ab}}\alpha_j$. For a nonempty $\mathcal S_{ab}$,
\begin{equation}
 |\xi_{ab}^{(\ell)}|
 \leq a_{\mathcal S}\max_{j\in \mathcal S_{ab}}
              |G_j^{(\ell)}(a)-G_j^{(\ell)}(b)|,
 \qquad 0\leq a_{\mathcal S}\leq1
 \label{eq:app-shared-weight-bound}
\end{equation}
For any finite layer evidence vector, define its mean $\bar\xi_{ab}$,
mean absolute magnitude $\nu_{ab}$, agreement $\rho_{ab}$, and net evidence $e_{ab}$ by
\begin{equation}
 \bar\xi_{ab}=\frac{1}{|\mathcal L|}\sum_\ell \xi_{ab}^{(\ell)},\quad
 \nu_{ab}=\frac{1}{|\mathcal L|}\sum_\ell|\xi_{ab}^{(\ell)}|,\quad
 \rho_{ab}=\frac{|\bar\xi_{ab}|}{\nu_{ab}+\epsilon_\rho},\quad
 e_{ab}=\rho_{ab}\bar\xi_{ab}
 \label{eq:app-rho}
\end{equation}
where $\epsilon_\rho>0$. Then $0\leq\rho_{ab}<1$ and
$|e_{ab}|\leq|\bar\xi_{ab}|\leq\nu_{ab}$. If $\bar\xi_{ab}\ne0$, $e_{ab}$ has its sign;
if $\bar\xi_{ab}=0$, then $e_{ab}=0$. Negating every layer contribution leaves
$\rho_{ab}$ unchanged and negates $e_{ab}$.
\end{caveatprop}

\begin{proof}
The triangle inequality gives
\begin{equation}
 |\xi_{ab}^{(\ell)}|
 \leq\sum_{j\in \mathcal S_{ab}}\alpha_j
             |G_j^{(\ell)}(a)-G_j^{(\ell)}(b)|
\end{equation}
which is at most the maximum magnitude times $a_{\mathcal S}$. For an empty selected
set the evidence is zero. Another application of the triangle inequality
gives $|\bar\xi_{ab}|\leq\nu_{ab}$, hence
$\rho_{ab}\leq \nu_{ab}/(\nu_{ab}+\epsilon_\rho)<1$ when $\nu_{ab}>0$ and $\rho_{ab}=0$ when $\nu_{ab}=0$.
Multiplying $\bar\xi_{ab}$ by the nonnegative factor $\rho_{ab}$ proves the magnitude and
sign statements. Negation changes $\bar\xi_{ab}$ to $-\bar\xi_{ab}$ and leaves both $|\bar\xi_{ab}|$
and $\nu_{ab}$ unchanged.
\end{proof}

If the idealized expression omits $\epsilon_\rho$ and $\nu_{ab}>0$, then
$\rho_{ab}=1$ exactly when all nonzero layer contributions have the same sign,
by the equality condition for the scalar triangle inequality. With the
implemented positive stabilizer, the ratio is instead strictly less than
one. Renormalizing $\alpha$ on the selected set removes the factor
$a_{\mathcal S}$ from Equation \ref{eq:app-shared-weight-bound}; a subset carrying
arbitrarily small original proposal attention then receives unit total
weight. Shared proposal weights preserve the attention mass carried
by the selected subset.

\subsection{Candidate exchange and role quotas}
\label{app:exchange}

With a common positive threshold $\delta$, define four disjoint roles:
\begin{equation}
\begin{aligned}
 \mathcal T_1(a,b)&=\{j\in \mathcal P:D_j(a,b)>\delta,\ G_j(a)>\delta\},\\
 \mathcal T_2(a,b)&=\{j\in \mathcal P:D_j(a,b)>\delta,\ G_j(a)\leq\delta\},\\
 \mathcal T_3(a,b)&=\{j\in \mathcal P:D_j(a,b)<-\delta,\ G_j(b)>\delta\},\\
 \mathcal T_4(a,b)&=\{j\in \mathcal P:D_j(a,b)<-\delta,\ G_j(b)\leq\delta\}
\end{aligned}
\label{eq:app-roles}
\end{equation}
These represent support for $a$, suppression of $b$, support for $b$, and
suppression of $a$, respectively. In $\mathcal T_2$, $G_j(b)=G_j(a)-D_j(a,b)<0$;
in $\mathcal T_4$, the analogous inequality gives $G_j(a)<0$. The condition
$G_j(a)\leq\delta$ includes small positive values up to $\delta$.

For $0<f\leq1$, define the mirrored retention rates
\begin{equation}
 (f_1,f_2,f_3,f_4)=(f,\min(2f,1),f,\min(2f,1))
 \label{eq:app-role-rates}
\end{equation}
For each role with $n_r$ tokens, select $k_r=\lceil f_r n_r\rceil$ if
$n_r>0$, and zero otherwise. Tokens are ordered by descending
$|D_j(a,b)|$, with ties resolved by a fixed ascending token identifier.
The selected union is $\mathcal S_{ab}$. SPEAR uses $f=0.05$,
giving rates $(0.05,0.10,0.05,0.10)$. These rates change only selection;
the shared weights $\alpha_j$ and signed evidence are not multiplied by
the retention-rate ratio, and no global quota truncates the union.
Appendix \ref{app:implementation} gives the algorithm and its configuration.

\begin{caveatprop}[Pairwise exchange antisymmetry]
\label{prop:pair-exchange}
Keep $\mathcal C$, its center, $\mathcal P$, $G$, and $\alpha$ fixed. Under the role-wise
selection rule above, exchanging $a$ and $b$ yields
\begin{equation}
 \mathcal S_{ba}=\mathcal S_{ab},\qquad
 \xi_{ba}^{(\ell)}=-\xi_{ab}^{(\ell)},\qquad
 \rho_{ba}=\rho_{ab},\qquad e_{ba}=-e_{ab}
 \label{eq:app-exchange-result}
\end{equation}
\end{caveatprop}

\begin{proof}
The comparison changes sign: $D_j(b,a)=-D_j(a,b)$. Direct substitution in
Equation \ref{eq:app-roles} gives
$\mathcal T_1(b,a)=\mathcal T_3(a,b)$ and $\mathcal T_2(b,a)=\mathcal T_4(a,b)$, with the other two
identities following by exchanging the pairs. Thus each physical role group
has the same size after relabeling. Since $f_1=f_3$ and $f_2=f_4$, it also
has the same retention rate and integer quota. Its absolute comparison
scores and token-identifier tie breaks are unchanged, so the same tokens
are selected. For each selected token the layer comparison changes sign,
while its weight is unchanged. Equation \ref{eq:app-layer-evidence}
therefore changes sign. Proposition \ref{prop:agreement} gives the last
two conclusions.
\end{proof}

This proposition concerns one fixed candidate pair. In the complete rule,
the unmodified winner $b$ is the reference and $e_a=e_{ab}$, $e_b=0$.
Different challengers may select different token sets. Pairwise antisymmetry
therefore does not imply the cycle identity $e_{ab}+e_{bc}=e_{ac}$ or
invariance of the entire rule to replacing its winner reference.

\begin{caveatprop}[Rounding with role-specific retention rates]
\label{prop:role-budget}
Let $M$ be the number of nonempty roles and let $N_{\rm valid}=\sum_r n_r$.
Define $Q=\sum_r f_r n_r$, with $0<f_r\leq1$ for each nonempty role.
If $N_{\rm valid}>0$, the role-wise rule satisfies
\begin{equation}
 Q\leq|\mathcal S_{ab}|<Q+M\leq Q+4,
 \qquad M\leq|\mathcal S_{ab}|\leq N_{\rm valid}
 \label{eq:app-rounding-bound}
\end{equation}
At the default rates, writing $N_{\rm sup}=n_1+n_3$ and
$N_{\rm suppress}=n_2+n_4$ gives
$Q=0.05N_{\rm sup}+0.10N_{\rm suppress}$.
More generally, Proposition \ref{prop:pair-exchange} continues to hold for
an integer quota rule if its quotas transform under
$(\mathcal T_1,\mathcal T_2,\mathcal T_3,\mathcal T_4)\mapsto(\mathcal T_3,\mathcal T_4,\mathcal T_1,\mathcal T_2)$ by the same permutation,
and within-role ordering remains unchanged.
\end{caveatprop}

\begin{proof}
For each nonempty role, $f_rn_r\leq\lceil f_rn_r\rceil<f_rn_r+1$.
Summing over the disjoint roles gives the first bound. Since $0<f_r\leq1$
and $n_r$ is a positive integer, $1\leq\lceil f_rn_r\rceil\leq n_r$,
which gives the lower and capacity bounds. For the generalized statement,
permutation-equivariant
quotas assign the same integer count to each physical group after exchange.
The proof of Proposition \ref{prop:pair-exchange} then applies unchanged.
\end{proof}

Thus the default rule does not impose an exact overall retention percentage.
Before rounding, its overall rate is
$0.05+0.05N_{\rm suppress}/N_{\rm valid}$; small roles may retain a much
larger fraction after rounding. At $f\geq0.5$ the suppression rates
saturate at one, and at $f=1$ every valid token is retained.

\paragraph{Equal-rate control with a matched total count.}
To test whether suppression preference matters beyond selecting more
tokens, let $N=|\mathcal S_{ab}|$ under Equation \ref{eq:app-role-rates} and assign
continuous control quotas
\begin{equation}
 q_r^{\rm ctrl}=\min\{n_r,\max\{\mathbf{1}[n_r>0],t n_r\}\},
 \qquad \sum_r q_r^{\rm ctrl}=N
 \label{eq:app-matched-count}
\end{equation}
Such quotas exist because $M\leq N\leq N_{\rm valid}$ and the sum is
continuous and nondecreasing in $t$, from $M$ at $t=0$ to
$N_{\rm valid}$ at $t=1$. The vector of quotas is unique even if a
boundary value admits several choices of $t$. For integer capacities and
total, it is computed using rational arithmetic: fix quotas below one
to one, recompute $t$ from the residual count divided by the remaining
total capacity, and repeat. No upper saturation occurs before $t=1$.

Take the floor of each control quota and assign the remaining units to
the largest exact fractional remainders among nonfull roles. Break a tied
remainder by the token identifier of the physical group's next unselected
token in its $|D|$ ordering. The allocation yields total $N$, respects capacities,
and retains at least one token per nonempty role. The continuous quotas,
their remainders, and the physical tie keys move with the role permutation;
the generalized statement of Proposition \ref{prop:role-budget} therefore
preserves pairwise exchange antisymmetry. A fixed role-index tie break does
not provide that guarantee. The control uses the same within-role ranking
and downstream evidence rule, so it changes the allocation of a matched
count rather than the total count itself.

\subsection{Candidate-mass-preserving output calibration}
\label{app:calibration}

Let $P_{\mathcal C}=\sum_{c\in \mathcal C}p_c>0$ and $q_c=p_c/P_{\mathcal C}$.
For a fixed finite evidence vector $\boldsymbol{e}$ and a nonnegative step $\eta$, define
\begin{equation}
 Z(\eta)=\sum_{c\in \mathcal C}q_c\exp(\eta e_c),\qquad
 q_{\eta,c}=\frac{q_c\exp(\eta e_c)}{Z(\eta)},\qquad
 p'_v=
 \begin{cases}
 P_{\mathcal C}q_{\eta,v},&v\in \mathcal C,\\
 p_v,&v\notin \mathcal C
 \end{cases}
 \label{eq:app-calibration}
\end{equation}
The method uses $e_b=0$ at the original winner. It returns the unmodified
distribution when no challenger has positive evidence; the identities below
concern an applied update, including its zero-step limit.

\begin{caveatprop}[Preserved mass and exact odds]
\label{prop:calibration-mass}
The update in Equation \ref{eq:app-calibration} is a valid probability
distribution, preserves the total candidate mass $P_{\mathcal C}$, and leaves each
noncandidate probability unchanged. For any $a,b\in \mathcal C$,
\begin{equation}
 \log\frac{p'_a}{p'_b}-\log\frac{p_a}{p_b}
 =\eta(e_a-e_b)
 \label{eq:app-exact-odds}
\end{equation}
An equivalent full-vocabulary logit update is
\begin{equation}
 z'_v=
 \begin{cases}
 z_v+\eta e_v-\log Z(\eta),&v\in \mathcal C,\\
 z_v,&v\notin \mathcal C
 \end{cases}
 \label{eq:app-equivalent-logits}
\end{equation}
Adding a common constant to all entries of $\boldsymbol{e}$ changes neither $\boldsymbol q_\eta$
nor $\boldsymbol{p}'$.
\end{caveatprop}

\begin{proof}
All candidate weights in Equation \ref{eq:app-calibration} are nonnegative
and sum to one after division by $Z(\eta)$. They therefore contribute
exactly $P_{\mathcal C}$ to $\boldsymbol{p}'$, while the unchanged complement contributes $1-P_{\mathcal C}$.
Taking the ratio of two candidate probabilities cancels both $P_{\mathcal C}$ and
$Z(\eta)$, proving Equation \ref{eq:app-exact-odds}.
Let $Z_{\mathcal C}^{(0)}=\sum_{c\in \mathcal C}\exp z_c$, so that $q_c=\exp z_c/Z_{\mathcal C}^{(0)}$.
Then
\begin{equation}
 \sum_{c\in \mathcal C}\exp z'_c
 =\frac{\sum_{c\in \mathcal C}\exp z_c\exp(\eta e_c)}{Z(\eta)}
 =Z_{\mathcal C}^{(0)}
\end{equation}
The full-vocabulary softmax denominator is unchanged, which proves the
equivalent logit expression. Finally, for any scalar $c_0$, replacing $e_c$ by $e_c+c_0$ multiplies
both the numerator and $Z(\eta)$ by $\exp(\eta c_0)$.
\end{proof}

With $e_b=0$, a positive $e_a$ increases the odds of $a$ relative to $b$.
The winner's absolute probability $p'_b=p_b/Z(\eta)$ decreases exactly
when $Z(\eta)>1$.
Other signed evidence values influence this normalizer. In particular,
fixing $e_b=0$ fixes a reference score, not a probability.

\subsection{KL monotonicity and the step-size constraint}
\label{app:kl-step}

The implemented conditional constraint has direction
$D_{\rm KL}(\boldsymbol q_\eta\|\boldsymbol{q})$, with the updated distribution in the first argument.
All logarithms in this appendix are natural.

\begin{caveatprop}[Monotonic KL along the exponential update]
\label{prop:kl-monotonicity}
Let $\psi(\eta)=\log Z(\eta)$ and
$\mathcal K(\eta)=D_{\rm KL}(\boldsymbol q_\eta\|\boldsymbol{q})$ for a fixed evidence vector. Then
\begin{equation}
\begin{aligned}
 \psi'(\eta)&=\mathbb E_{c\sim\boldsymbol q_\eta}[e_c],&
 \psi''(\eta)&=\operatorname{Var}_{c\sim\boldsymbol q_\eta}(e_c),\\
 \mathcal K(\eta)&=\eta\psi'(\eta)-\psi(\eta),&
 \mathcal K'(\eta)&=\eta\operatorname{Var}_{c\sim\boldsymbol q_\eta}(e_c)\geq0
 \quad (\eta\geq0)
\end{aligned}
\label{eq:app-kl-monotonicity}
\end{equation}
If $\boldsymbol{e}$ is nonconstant on the positive support of $\boldsymbol{q}$, then $\mathcal K$ is strictly
increasing for $\eta>0$.
\end{caveatprop}

\begin{proof}
Differentiating the finite positive sum $Z$ gives
\begin{equation}
 \psi'(\eta)=\frac{\sum_cq_ce_c\exp(\eta e_c)}{Z(\eta)}
            =\mathbb E_{c\sim\boldsymbol q_\eta}[e_c]
\end{equation}
A second derivative yields
$\mathbb E_{c\sim\boldsymbol q_\eta}[e_c^2]-(\mathbb E_{c\sim\boldsymbol q_\eta}[e_c])^2$.
From $\log(q_{\eta,c}/q_c)=\eta e_c-\psi(\eta)$,
\begin{equation}
 \mathcal K(\eta)=\sum_cq_{\eta,c}\bigl(\eta e_c-\psi(\eta)\bigr)
        =\eta\psi'(\eta)-\psi(\eta)
\end{equation}
Differentiating cancels the first-derivative terms and leaves
$\mathcal K'(\eta)=\eta\psi''(\eta)$. At a finite step, the update preserves the
positive support of $\boldsymbol{q}$. Hence a nonconstant $\boldsymbol{e}$ on that support has strictly
positive variance, proving strict monotonicity for $\eta>0$.
\end{proof}

Since $\mathcal K(0)=0$ and $\mathcal K$ is continuous and nondecreasing, a valid step under
budget $\kappa$ is chosen within $[0,\eta_{\max}]$: use $\eta_{\max}$
if it satisfies the budget, and otherwise bisect this interval. The procedure
does not increase $\eta$ beyond its cap to exhaust the budget. Constant
evidence produces no distribution change, and a zero budget permits the
zero-step update. The decision to require a positive challenger is a separate
algorithmic trigger, not a consequence of the KL constraint.

\begin{caveatprop}[Variational characterization]
\label{prop:variational-update}
For $\eta>0$, $\boldsymbol q_\eta$ uniquely maximizes
\begin{equation}
  \langle\boldsymbol r,\boldsymbol e\rangle-\frac{1}{\eta}D_{\rm KL}(\boldsymbol r\|\boldsymbol{q})
  \label{eq:app-variational-objective}
\end{equation}
over distributions $\boldsymbol r$ supported on the positive support of $\boldsymbol{q}$.
\end{caveatprop}

\begin{proof}
The log-ratio identity used above gives
\begin{equation}
 D_{\rm KL}(\boldsymbol r\|\boldsymbol q_\eta)
 =D_{\rm KL}(\boldsymbol r\|\boldsymbol{q})-\eta\langle\boldsymbol r,\boldsymbol e\rangle+\psi(\eta)
\end{equation}
Rearrangement expresses Equation \ref{eq:app-variational-objective} as
$\psi(\eta)/\eta-D_{\rm KL}(\boldsymbol r\|\boldsymbol q_\eta)/\eta$. Nonnegativity of KL,
with equality only when the distributions agree, proves the claim.
\end{proof}

For the supplied evidence vector, the objective balances expected
evidence against departure from the original candidate distribution.

\subsection{Distributional bounds and their limits}
\label{app:bounded-perturbation}

We use total variation
$\operatorname{TV}(\boldsymbol r,\boldsymbol{s})=\frac12\sum_i|r_i-s_i|$.

\begin{caveatprop}[Full-vocabulary divergence and total variation]
\label{prop:full-distribution-bound}
Under Equation \ref{eq:app-calibration},
\begin{equation}
\begin{aligned}
 D_{\rm KL}(\boldsymbol{p}'\|\boldsymbol{p})&=P_{\mathcal C} D_{\rm KL}(\boldsymbol q_\eta\|\boldsymbol{q}),
 \\
 \operatorname{TV}(\boldsymbol{p}',\boldsymbol{p})&=P_{\mathcal C}\operatorname{TV}(\boldsymbol q_\eta,\boldsymbol{q})
\end{aligned}
\label{eq:app-full-kl}
\end{equation}
Consequently, $D_{\rm KL}(\boldsymbol q_\eta\|\boldsymbol{q})\leq\kappa$ implies
\begin{equation}
 D_{\rm KL}(\boldsymbol{p}'\|\boldsymbol{p})\leq P_{\mathcal C}\kappa,\qquad
 \operatorname{TV}(\boldsymbol{p}',\boldsymbol{p})\leq P_{\mathcal C}\sqrt{\kappa/2}
 \label{eq:app-tv-budget}
\end{equation}
\end{caveatprop}

\begin{proof}
The complement of $\mathcal C$ contributes zero to both the KL and the absolute
probability difference. Within $\mathcal C$, the ratio $p'_c/p_c=q_{\eta,c}/q_c$
and the difference $p'_c-p_c=P_{\mathcal C}(q_{\eta,c}-q_c)$ give
Equation \ref{eq:app-full-kl}.

For completeness, the needed form of Pinsker's inequality follows by
aggregating an arbitrary pair $(\boldsymbol r,\boldsymbol{s})$ onto the event
$\mathcal A=\{i:r_i\geq s_i\}$. Put $x=\sum_{i\in\mathcal A}r_i$ and $y=\sum_{i\in\mathcal A}s_i$, so that
$x-y=\operatorname{TV}(\boldsymbol r,\boldsymbol{s})$. The log-sum inequality on $\mathcal A$ and its
complement gives
\begin{equation}
 D_{\rm KL}(\boldsymbol r\|\boldsymbol{s})\geq
 d_{\rm bin}(x\|y):=x\log\frac{x}{y}+(1-x)\log\frac{1-x}{1-y}
\end{equation}
The log-sum inequality itself follows from Jensen's inequality for the convex
function $u\log u$: on $\mathcal A$, use normalized weights $s_i/y$ and
arguments $r_i/s_i$, and multiply by $y$; apply the same argument to
the complement. For fixed $0<y<1$, the binary divergence has value and
first derivative zero at $x=y$, and
\begin{equation}
 \frac{\partial^2}{\partial x^2}d_{\rm bin}(x\|y)
 =\frac1x+\frac1{1-x}=\frac1{x(1-x)}\geq4
\end{equation}
Integrating this lower bound twice gives $d_{\rm bin}(x\|y)\geq2(x-y)^2$;
endpoint cases follow by limits. Thus
$\operatorname{TV}(\boldsymbol r,\boldsymbol{s})\leq\sqrt{D_{\rm KL}(\boldsymbol r\|\boldsymbol{s})/2}$.
Apply this to $(\boldsymbol q_\eta,\boldsymbol{q})$ and use Equation \ref{eq:app-full-kl}.
\end{proof}

\begin{caveatprop}[Odds bounds and the threshold for changing the winner]
\label{prop:winner-threshold}
Let $e_{\min}=\min_{c\in \mathcal C}e_c$, $e_{\max}=\max_{c\in \mathcal C}e_c$, and
$0\leq\eta\leq\eta_{\max}$. Then, for $a,b,c\in \mathcal C$,
\begin{equation}
\begin{aligned}
 \left|\log\frac{p'_a}{p'_b}-\log\frac{p_a}{p_b}\right|
 &\leq\eta_{\max}(e_{\max}-e_{\min}),\\
 |\log(p'_c/p_c)|&\leq\eta_{\max}(e_{\max}-e_{\min})
\end{aligned}
\label{eq:app-log-bound}
\end{equation}
If $b$ is the original winner and $e_b=0$, then $p'_a>p'_b$ exactly when
\begin{equation}
 \eta e_a>\log(p_b/p_a)
 \label{eq:app-winner-threshold}
\end{equation}
If $\mathcal C$ is a natural top-$K$ set, a noncandidate cannot strictly exceed all
candidates after a mass-preserving update.
\end{caveatprop}

\begin{proof}
The first bound follows from Equation \ref{eq:app-exact-odds} and
$|e_a-e_b|\leq e_{\max}-e_{\min}$. Since $\boldsymbol{q}$ sums to one,
\begin{equation}
 \exp(\eta e_{\min})\leq Z(\eta)\leq\exp(\eta e_{\max})
\end{equation}
Combining these inequalities with
$\log(p'_c/p_c)=\eta e_c-\log Z(\eta)$ proves the second bound.
Taking the sign of the updated log ratio in
Equation \ref{eq:app-exact-odds} gives the exact threshold.
Finally, a natural top-$K$ set satisfies
$\min_{c\in \mathcal C}p_c\geq\max_{v\notin \mathcal C}p_v$. Candidate mass preservation
implies
\begin{equation}
 \max_{c\in \mathcal C}p'_c\geq P_{\mathcal C}/K
 \geq\min_{c\in \mathcal C}p_c\geq\max_{v\notin \mathcal C}p'_v
\end{equation}
which proves the final claim; boundary ties depend on the decoder's tie rule.
\end{proof}

In particular, the original winner stays strictly ahead of all other
candidates if, for every $a\ne b$,
\begin{equation}
 \log(p_b/p_a)>\eta_{\max}\max(e_a,0)
\end{equation}
Without such a margin condition, an arbitrarily small distributional change
may change a greedy token. For example, take
$\boldsymbol{q}=(1/2+\varepsilon,1/2-\varepsilon)$ and
$\boldsymbol r=(1/2-\varepsilon,1/2+\varepsilon)$. Their winners differ, whereas
\begin{equation}
 D_{\rm KL}(\boldsymbol r\|\boldsymbol{q})
 =2\varepsilon\log\frac{1/2+\varepsilon}{1/2-\varepsilon}
 \longrightarrow0\qquad\text{as }\varepsilon\longrightarrow0
\end{equation}
The pair also has a representation as an exponential update with the first
candidate's evidence zero and positive evidence for the second.

The constraints characterize the next-token distribution at a fixed
prefix. A changed token alters later prefixes; extending the bound to
a sequence requires conditional policies at those prefixes and the
chain rule for divergence. Benchmark evaluation measures how these
local updates affect complete answers.